\documentclass{midl} 

\usepackage{mwe} 
\usepackage{booktabs}
\usepackage{longtable}
\usepackage{graphicx}
\usepackage{tikz}
\usetikzlibrary{positioning, arrows.meta}

\usepackage{placeins}
                    
\jmlrvolume{-- Under Review}
\jmlryear{2027}
\jmlrworkshop{Full Paper -- MIDL 2027 submission}
\editors{Under Review for MIDL 2027}

\title[Confidence of Pathology Foundation Models Across Cohorts]{When Good Classification Is Not Enough: Evaluating Calibration and Predictive Reliability of Frozen Pathology Foundation-Model
Features Under Cohort Shift for ILC vs IDC Classification}

\midlauthor{\Name{Carmel Prosper SAGBO\nametag{$^{1}$}} \orcid{0009-0009-4224-8665} \Email{csagbo@andrew.cmu.edu}\\
\AND
\Name{Iffanice Houndayi\midljointauthortext{Contributed equally}\nametag{$^{1}$}} \orcid{0000-0000-0000-0000}\Email{ibh@alumni.cmu.edu}\\ 
\AND
\Name{Mahounan Pericles Adjovi\midlotherjointauthor\nametag{$^{2}$}} \orcid{0009-0006-1284-5563} \Email{mahounanpericles.adjovi@bth.se}\\
\AND
\Name{Moise Busogi\midlotherjointauthor\nametag{$^{1}$}} \orcid{}\Email{mbusogi@andrew.cmu.edu}\\
\addr $^{1}$ Carnegie Mellon University\\
\addr $^{2}$ Blekinge Institute of Technology
}

\begin{document}

\maketitle

\begin{abstract}
Two common breast cancers, invasive lobular carcinoma (ILC) and invasive ductal carcinoma (IDC), can be distinguished from tissue images. But a model that distinguishes them well is not necessarily one whose confidence can be trusted. We examine how these two qualities behave on new patients, and why evaluating one without the other can give an incomplete picture of a model's performance. We trained classifiers on frozen features from two pathology foundation models (UNI2-h and Virchow2) and an ImageNet-pretrained ResNet-$18$ using TCGA-BRCA\footnote{The Cancer Genome Atlas Breast Invasive Carcinoma} (348 patients), then evaluated them without retraining on an independent CPTAC-BRCA\footnote{Clinical Proteomic Tumor Analysis Consortium Breast Invasive Carcinoma Collection} cohort ($106$ patients). Phikon-v2 was excluded because its pretraining data overlap with both cohorts. Both foundation models retained strong discrimination on CPTAC-BRCA (AUROC $0.88$--$0.92$), but their confidence behaved differently: UNI2-h showed substantial calibration degradation, while Virchow2 remained closer to its development-cohort performance. A prior-odds adjustment using the new cohort’s class prevalence improved calibration across the evaluated pipelines, while changing how image patches were selected also affected prediction reliability. By examining discrimination, confidence, and image processing together, this work offers an evaluation framework for assessing when pathology AI predictions can be trusted under cohort shift. We also release the evaluation code and a decoder that recovers 56 slides that standard tools could not read.
\end{abstract}


\section{Introduction}
\label{sec:intro}
Clinical classification of breast cancer subtypes from H\&E-stained histological sections is a complex and important task for physicians \cite{christgen_inter-observer_2022}. Specifically, distinguishing invasive lobular carcinoma (ILC, $\sim 10$--$15\%$) from invasive ductal carcinoma (IDC, $\sim 70$--$80\%$) \cite{noauthor_breast_2026} can present diagnostic challenges for pathologists. 
These are the two most common invasive histological subtypes of breast cancer \cite{noauthor_breast_2026}, and they differ in their growth patterns, metastatic distribution, and response to therapy \cite{yu_invasive_2025,pramod_comprehensive_2021}.
In particular, ILC often infiltrates as single-file rows of discohesive cells \citep{christgen_inter-observer_2022,pramod_comprehensive_2021}, one of several features pathologists weigh, and studies report only moderate interobserver agreement when pathologists assess H\&E-stained sections alone
\citep{christgen_inter-observer_2022}.

Computational pathology approaches this task by dividing each gigapixel whole-slide image (WSI) into tiles and aggregating tile-level information into a slide-level prediction \citep{al-thelaya_applications_2023,ghaffari_laleh_benchmarking_2022}. Because fine-tuning large backbones on many tiles per slide is computationally costly \citep{komura_machine_2025}, a well-established alternative is to extract features once with a frozen pathology foundation model, such as UNI2-h \citep{chen_towards_2024}, Virchow2 \citep{zimmermann_virchow2_2024}, or Phikon-v2 \citep{filiot_phikon-v2_2024}, and to train only a lightweight downstream head \citep{neidlinger_benchmarking_2026}. These representations, however, also encode acquisition-related signals such as staining, scanner, or institution \citep{chai_impact_2026,carretero_center_2026, kim_contrastive_2026}, and a head is usually developed on one curated cohort and then applied to another with its own sites, tissue sampling, and class mix. Strong classification on the development cohort therefore does not establish that the resulting probabilities remain reliable in a different clinical setting \citep{ovadia_can_2019}.

This distinction matters because a model can keep ranking patients correctly while assigning probabilities that no longer reflect how likely each diagnosis is, which makes its confidence misleading for decision support. Calibration, uncertainty estimation, and selective prediction are complementary ways to judge whether a prediction can be relied on, when a case should be referred for human review, and what information is needed to adapt predictions to a new setting \citep{riley_evaluation_2024}. Their value in practice, however, depends on their assumptions, on what is known about the receiving cohort, and on whether they persist when the image-processing pipeline changes.

Prior work shows that H\&E images support ILC versus IDC discrimination with CNNs trained for the task and validated on independent cohorts \citep{ektefaie_integrative_2021}, but it predates pathology foundation models and does not evaluate frozen-feature pipelines, and domain-variation studies \citep{huang_knowledge-guided_2025,chai_impact_2026,carretero_center_2026} do not separate discrimination from reliability on an independent cohort. We therefore study the transfer of frozen-feature ILC--IDC classifiers from a balanced TCGA-BRCA development cohort to an independent, naturally imbalanced CPTAC-BRCA cohort, evaluated zero-shot (Definition~\ref{def:zero-shot-eval}, Appendix~\ref{app:zero-shot-ext}), and ask one central question: \emph{do classification performance and predictive reliability transfer together?} We address it by investigating four research questions. \textbf{RQ1 (Discrimination):} To what extent do frozen pathology  foundation-model features retain their discriminative performance for ILC versus IDC classification under external cohort shift? \textbf{RQ2 (Predictive reliability):} How does cohort shift affect  probability calibration, conformal coverage, and the effectiveness of selective prediction? \textbf{RQ3 (Recalibration):} To what extent can post-hoc recalibration improve predictive reliability, and how does its effectiveness depend on the availability of target-cohort information? \textbf{RQ4 (Pipeline sensitivity):} How sensitive are discrimination  and predictive reliability to image preprocessing choices, particularly tile selection and slide decoding?

Our study makes four contributions. \textbf{First (C1)}, we demonstrate that strong discriminative performance does not necessarily translate into reliable confidence estimates under cohort shift. In our original pipeline, UNI2-h achieves the highest external AUROC but exhibits the poorest probability calibration, the lowest conformal coverage for IDC, and a decline in discriminative performance when low-confidence predictions are excluded. \textbf{Second (C2)}, we investigate the effectiveness of recalibration strategies under different levels of access to target-cohort information (Section~\ref{sec:calibration}). Recalibration using only the development cohort improves calibration for UNI2-h but degrades it for Virchow2. Incorporating target-cohort class prevalence reduces the Brier score across all evaluated pipelines, although these improvements can come at the expense of sensitivity to ILC, the minority class. \textbf{Third (C3)}, we demonstrate that predictive reliability depends on the entire computational pipeline rather than the foundation model alone. Changes in tile selection have little effect on discrimination but substantially reduce conformal coverage for IDC in Virchow2. For UNI2-h, the observed calibration improvement cannot be attributed solely to tile selection because of concurrent changes in slide decoding (Appendix~\ref{app:tile-selection}). These findings highlight the importance of evaluating predictive reliability at the level of the complete computational pipeline. \textbf{Fourth (C4)}, we provide an open-source DICOM decoder that recovers 56 of the 106 CPTAC-BRCA slides that standard software failed
to read (Appendix~\ref{app:cptac-decoding}), alongside our evaluation code. This engineering contribution improves the completeness of the external evaluation cohort without necessarily ensuring its representativeness.
The remainder of the paper is organized as follows.
Section~\ref{sec:related} reviews related work, Sections~\ref{sec:datasets} and~\ref{sec:methods} describe the data and methods, Section~\ref{sec:results} answers RQ1--RQ4, Section~\ref{sec:discussion} discusses implications and limitations, and Section~\ref{sec:conclusion} concludes.

\section{Related Work}
\label{sec:related}
\paragraph{ILC and IDC as a classification problem.}
Distinguishing breast cancer subtypes has long been a complex clinical task, explored from the morphological level down to the molecular level, using multiple sources of patient data to delineate the properties that characterize each subtype \citep{tcga2012comprehensive}. Among the data routinely available at diagnosis, the histology of H\&E-stained biopsy and resection slides remains central \citep{ektefaie_integrative_2021}. \citet{ektefaie_integrative_2021} trained Inception-v3 convolutional neural networks (CNNs) on TCGA-BRCA H\&E tiles, reaching a patient-level AUROC of 0.920 for lobular versus ductal histological type on their held-out TCGA test set, and validated on two independent cohorts that contained few lobular cases. ILC's diffuse growth pattern and subtle, less distinct clinical and radiologic findings make it particularly complex to diagnose \cite{handelsman2026ilc}, and it is a distinct entity at both the histological and molecular levels \cite{ciriello2015comprehensive, pramod_comprehensive_2021}.

\textbf{Whole-slide images and pathology foundation models.} Pathology foundation models provide reusable tile representations for the
established tiling-based WSI pipeline \citep{al-thelaya_applications_2023,ghaffari_laleh_benchmarking_2022,neidlinger_benchmarking_2026}. UNI \citep{chen_towards_2024} is a self-supervised model pretrained on over 100 million images from more than 100,000 H\&E WSIs; UNI2-h, the version we evaluate, scales it to a ViT-H/14 (681M parameters) trained on a larger proprietary corpus (Table~\ref{tab:backbones-41}). Virchow2 \citep{zimmermann_virchow2_2024}, the successor to Virchow \citep{vorontsov_foundation_2024}, is a ViT-H trained on about 3.1 million WSIs, and CONCH \citep{lu_visual-language_2024} is a vision--language model. Phikon-v2 \citep{filiot_phikon-v2_2024} was pretrained on PANCAN-XL, which includes 29,502 TCGA and 6,193 CPTAC WSIs \citep{noauthor_owkinphikon-v2_2024}, the overlap behind its exclusion from our external evaluation. Each model reports strong results on its own evaluation suite, but those suites are not directly comparable.

\textbf{Calibration and uncertainty in cancer diagnosis.} Three properties are often conflated. Calibration asks whether predicted probabilities match observed frequencies; predictive uncertainty asks whether a model can flag the individual predictions it is likely to get wrong; and clinical utility asks whether acting on that information improves a decision. A model can be calibrated on average yet fail to flag hard cases, or flag hard cases while being miscalibrated, and neither shows clinical benefit. In computational pathology, uncertainty has mainly been used to flag cases for review: \citet{dolezal2022uncertainty} thresholded Monte Carlo dropout uncertainty, with thresholds chosen on training data only, for lung adenocarcinoma versus squamous cell carcinoma, raising AUROC among high-confidence CPTAC predictions from 0.93 to 0.99 at the cost of flagging about a quarter of predictions, with a weaker benefit under class imbalance. Benchmarks under domain shift found calibration poor for most uncertainty methods, with no method best everywhere \citep{mehrtens2023benchmarking}, and predictive uncertainty in general degrades under dataset shift \citep{ovadia_can_2019}. These studies used task-trained CNNs, so whether frozen foundation-model pipelines keep reliable probabilities under shift remains open.

\textbf{Conformal and selective prediction for human review.} Conformal prediction \citep{vovk2005algorithmic,angelopoulos2023conformal} returns a set of plausible labels with a guaranteed coverage level when calibration and test data are exchangeable; class-conditional (Mondrian) conformal prediction gives this coverage separately per class \citep{vovk2012conditional}, and selective prediction abstains on the least confident cases and evaluates the retained ones as a risk--coverage curve \citep{geifman_selective_2017}. Both are natural mechanisms for referring uncertain slides to a pathologist, and conformal prediction has been reviewed for clinical use \citep{vazquez2022clinical}. \citet{olsson2022conformal} applied Mondrian conformal prediction to prostate biopsies and sharply reduced errors among confident predictions on the development laboratory's data, but the calibration was no longer valid on external scanner and laboratory test sets, and in real-world pathology data pathologist disagreement also breaks exchangeability \citep{boman_conformal_2026}. In practice, cohort shift removes the coverage guarantee, so coverage must be measured; with a small minority class that measurement is imprecise; sets can be empty or uninformative; and abstention helps only if the retained cases are more accurate and the referral workflow can absorb the rest. Section~\ref{sec:calibration} gives the confidence score and risk measure we use.

\textbf{Recalibration under prevalence shift.} Platt scaling refits a two-parameter sigmoid to a classifier's scores \citep{platt1999probabilistic}\footnote{Platt recalibration fits a logistic regression on a model's scores so that its predicted probabilities match observed frequencies: among cases predicted at 80\%, about 80\% should be positive.}, while a change in class prevalence can be handled by adjusting outputs to the new prior \citep{saerens2002adjusting}, assuming label shift: class-conditional score distributions stay fixed while only the prevalence changes. Across 30 medical imaging tasks, prevalence shift alone caused miscalibration and decision thresholds that did not transfer \citep{godau2023prevalence}. \citet{saerens2002adjusting} also estimate an unknown target prior by Expectation--Maximization; we do not, because CPTAC labels are available for evaluation (Section~\ref{sec:calibration}) and a pure label-shift estimator would not address the covariate-shift question we raise for UNI2-h (Section~\ref{sec:discussion}). The two operations differ in what they need: recalibration corrects the score-to-probability mapping, while prior adjustment needs the target cohort's class balance.

\section{Datasets}
\label{sec:datasets}
This study uses the \textbf{TCGA-BRCA} cohort \citep{tcga2012comprehensive} for model training and internal evaluation, and the \textbf{CPTAC-BRCA} cohort \citep{krug2020cptac} as the external, shifted cohort for evaluating discrimination, calibration, conformal coverage, and selective prediction.

\subsection{TCGA-BRCA: primary development cohort}
\label{sec:tcga-dataset}
This cohort consists of whole-slide H\&E images from The Cancer Genome Atlas breast cancer cohort (TCGA-BRCA), obtained through the NCI Genomic Data Commons (GDC), with the two classes under study, ILC and IDC. Histotype labels come from TCGA's own clinical \texttt{histological\_type} field. Three published expert re-reviews of TCGA-BRCA report ILC counts that differ from this field and from each other: 127 ILC among 817 reviewed tumors \citep{ciriello2015comprehensive}, 117 among 850 \citep{heng2017histological}, and 183 among 1{,}058 \citep{thennavan2021molecular}. Our label source should therefore not be read as a clinical-grade re-adjudication, and we state it explicitly because label provenance varies across TCGA-derived studies. We draw a balanced analytical sample of 174 ILC and 174 IDC patients ($n=348$, one slide per patient); full construction details are in
Appendix~\ref{app:cohort}. This sample is not an estimate of natural prevalence.
The sample is built by sampling ILC patients at random (the lower-count, limiting class) and matching IDC patients (the higher-count class) from the same tissue-source site where possible, topping up only the shortfall from our pooled IDC patients. This results in all 20 sites containing both classes; the full per-site breakdown is in Appendix~\ref{app:site-counts}.

\subsection{CPTAC-BRCA: external validation cohort}
\label{sec:cptac-dataset}
The external cohort contains whole-slide H\&E images from the Clinical Proteomic Tumor Analysis Consortium breast cancer cohort (CPTAC-BRCA) \citep{krug2020cptac}. Unlike TCGA, \textbf{the GDC carries no imaging for CPTAC-3} (confirmed against the GDC API: zero \texttt{Slide Image} \texttt{data\_type} entries). We therefore obtained the slides from the NCI Imaging Data Commons \citep{fedorov2021idc}, as DICOM Slide Microscopy objects under a CC~BY~4.0 license, rather than in the \texttt{.svs} format TCGA uses. OpenSlide ($\geq$4.0) \citep{goode2013openslide} reads both formats in principle, but not every CPTAC slide (below).

To build the external CPTAC cohort, we curated labels for 134 patients from the GDC clinical morphology and primary diagnosis fields ($98$ IDC, $12$ ILC, $24$ excluded as unlabeled, other, or mixed histology). Matching against available slide-microscopy data leaves 106 patients
($94$ IDC, $12$ ILC), an observed ILC prevalence of about $11.3$\%. Standard tooling (OpenSlide 4.0.1) failed to decode 56 of these 106 slides because of an unsupported JPEG-2000 transfer  syntax; our custom reader recovers all of them. With only 12 ILC patients, even a perfect $12/12$ detection gives an exact one-sided 95\% Clopper--Pearson lower bound of $0.779$ on ILC sensitivity \citep{clopper1934confidence}, so CPTAC can detect a gross failure of external generalization but cannot certify a precise external ILC sensitivity.   

TCGA-BRCA was balanced overall to enable a controlled comparison of classifier heads without letting the larger IDC class dominate internal model selection (fold-level ratios vary; Section~\ref{sec:cv}). CPTAC-BRCA was not rebalanced: we retained its observed prevalence of $88.7$\% IDC ($94$ IDC and $12$ ILC), because this observed class distribution is part of the cohort shift against which the TCGA-trained models are evaluated, not an estimate of prevalence in a broader deployment population.

\subsection{Preprocessing and feature extraction}
\label{sec:preprocessing}
All slides are resampled to 0.5\,\textmu m/pixel (the finest common target that requires only downsampling across the cohort; see the native-MPP range in Appendix ~\ref{app:cohort-pre-comp}) and tiled at $224\times224$ pixels, with tissue detected by Otsu thresholding \citep{otsu1979threshold} (up to 1{,}000 tiles per slide); TCGA and CPTAC go through the identical pipeline, and all backbones see identical tile coordinates. Frozen features come from four backbones: an ImageNet-pretrained \citep{deng2009imagenet} ResNet-18 \citep{he2016deep} (512-dim); UNI2-h \citep{chen_towards_2024} (ViT-H/14 \citep{dosovitskiy2021image}, 1536-dim); Phikon-v2 \citep{filiot_phikon-v2_2024} (ViT-L/16, 1024-dim); and Virchow2 \citep{zimmermann_virchow2_2024} (ViT-H/14, class and mean patch tokens concatenated, 2560-dim) (see Appendix~\ref{app:cohort-pre-comp}).

Because Phikon-v2's pretraining corpus includes TCGA and CPTAC slides, we exclude it from the CPTAC comparison and do not treat its internal TCGA results as equivalent to the other backbones'. 
This is a precaution based on dataset-level overlap; we have no evidence that any particular slide was seen in pretraining. \footnote{Code names used in some tables and figures: \texttt{baseline\_cnn} = ResNet-18, \texttt{uni2h} = UNI2-h, \texttt{gat\_mil} = GAT-MIL, \texttt{gat\_svm} = GAT-SVM.}

\section{Methods}
\label{sec:methods}

\subsection{Cross-validation and model selection}
\label{sec:cv}
We use site-grouped 5-fold cross-validation, in which no tissue-source site
is split across folds and both classes are present in every fold, repeated
across 5 seeds, in the spirit of the preserved-site validation recommended
for TCGA by \citet{howard2021impact}. Sites are assigned to folds by greedy
bin-packing; class balance is checked but not optimized, so fold class
ratios vary (from 40 ILC/30 IDC to 32/38; details in Appendix~\ref{app:protocol}). Each patient's final prediction averages its
out-of-fold probability across seeds, and 95\% confidence intervals come
from a patient-level bootstrap with 2,000 resamples of these seed-averaged
predictions; they do not include variation from retraining, weight initialization, fold assignment, or head selection \citep{efron1993introduction}. From each of the 25 seed--fold runs we also keep one trained checkpoint per backbone--head pair, which Section~\ref{sec:cptac-inference} uses to score the external cohort.

\subsection{Architecture and model ablations} \label{sec:heads}
For each of the four backbones (Section~\ref{sec:preprocessing}), we evaluated 11 classifier-head families, each run once at a single default hyperparameter configuration (50 epochs, Adam \citep{kingma2015adam}, learning rate $3\times10^{-4}$, dropout 0.25, no scheduler unless noted per head in our released configurations) detailed in Appendix ~\ref{app:arch_head_llm}.

\subsection{CPTAC inference protocol}
\label{sec:cptac-protocol}
\label{sec:cptac-inference}


For the CPTAC zero-shot check (Section~\ref{sec:cptac-results}), each of a backbone--head pair's 25 checkpoints (Section~\ref{sec:cv}) scores all 106 CPTAC patients, and a patient's final prediction is the unweighted mean of the 25 scores. The averaging rule matches the TCGA-internal protocol, but the ensembles differ: each TCGA prediction averages 5 out-of-fold scores, one per seed. For the torch-trained heads, TCGA out-of-fold predictions also come from the final training epoch, whereas the kept checkpoint is the epoch with the highest AUROC on that fold's held-out TCGA patients. The GAT-composite heads (GAT-LR, GAT-SVM) share this asymmetry through their GAT encoder; only plain LR and SVM use one model for both cohorts.
No patient-level CPTAC label is used for checkpoint selection or prediction (two analyses in Section~\ref{sec:calibration} use only CPTAC's aggregate prevalence), but TCGA-versus-CPTAC comparisons should be read with these differences in mind; we do not quantify their contribution (Section~\ref{sec:limitations}).

\subsection{Ablation grids (robustness checks, not model selection)}
\label{sec:ablations}
Two ablation grids were run at the full 348-patient scale: a \textbf{batch-size} sweep (gradient accumulation over $\{1,4,8,16\}$ patients per optimizer step; 6 torch-trained heads $\times$ 2 backbones $\times$ 4 batch sizes $=48$ runs) and an \textbf{SVM-kernel} sweep (linear, RBF, polynomial, and sigmoid kernels $\times$ 2 backbones $=8$ runs); both are reported in Appendix~\ref{app:full-svm}. A third grid (dropout $\times$ epochs $\times$ optimizer $\times$ scheduler, 144 runs) was run only in an earlier $n = 109$ pilot and not repeated at $n = 348$, so we do not carry its findings forward (Section~\ref{sec:limitations}).


\subsection{Calibration and conformal prediction}
\label{sec:calibration}
All analyses in this subsection are post hoc: they operate on the saved per-patient predictions (the seed-averaged TCGA out-of-fold predictions, $n=348$, and the CPTAC predictions, $n=106$) and retrain no model. We run them for the five pipelines in the matched comparison (UNI2-h and Virchow2, each with the attention and GAT-MIL heads, and the ResNet-18 baseline with its selected GAT-SVM head). We evaluate predictive reliability on CPTAC under four distinct operations, which we report separately:
\begin{enumerate}
\item \textbf{Raw predictions.} The locked models' probabilities, trained at a balanced prevalence ($\pi_{\mathrm{train}}=0.50$) and applied unchanged.
\item \textbf{Prior-odds adjustment.} A closed-form Bayesian adjustment that adds $\log\frac{\pi_{\mathrm{test}}}{1-\pi_{\mathrm{test}}}-\log\frac{\pi_{\mathrm{train}}}{1-\pi_{\mathrm{train}}}$ to the logit of each raw probability, with $\pi_{\mathrm{test}}=0.887$, CPTAC's observed IDC prevalence \citep{saerens2002adjusting}. It uses only this cohort-level prevalence, never patient-level CPTAC labels, but it does use target-cohort information and is therefore not fully label-free. It also assumes label shift, that is, that the class-conditional score distributions are the same in TCGA and CPTAC and only the prevalence differs, and, for exact recovery of the target posterior, a TCGA model whose outputs equal the true training-regime posterior (Proposition~\ref{prop:prior-odds}, Appendix~\ref{app:math}); since TCGA ECE is 0.069--0.114 (Table~\ref{tab:calibration}), we evaluate it as an assumption-based post-processing step, and its improvement does not show that these assumptions hold.
\item \textbf{Prevalence-aware Platt recalibration.} A two-parameter recalibration $\sigma(a\,\mathrm{logit}(p)+b)$ \citep{platt1999probabilistic}, fit by logistic regression on the TCGA out-of-fold predictions after resampling them with replacement to CPTAC's IDC prevalence (one stratified $2{,}000$-row set, $1{,}774$ IDC and 226 ILC, drawn once with seed 0; $(a, b)$ comes from this single fit).
It therefore uses the same cohort-level prevalence as the prior-odds adjustment, but no CPTAC prediction or patient label. We check the fit by $5$-fold cross-validation: the $348$ unique TCGA patients are split into five random folds first; within each fold, the training patients are resampled to a $2$,$000$-row set and the held-out patients to a separate $400$-row set, both at CPTAC's prevalence; the sigmoid is fit on the former and scored on the latter. Held-out Brier and ECE, averaged over the five folds, are $0.047$--$0.079$ and $0.042$--$0.062$ across the five pipelines; because each held-out set repeats draws from about $70$ patients, these are resampling-weighted estimates at the target prevalence, not metrics on $400$ independent observations. This checks generalization to unseen TCGA patients at CPTAC's prevalence, not to CPTAC itself. We then refit on the full resample and apply the resulting $(a, b)$ unchanged to CPTAC.
\item \textbf{TCGA-only Platt recalibration (prevalence-free).} The same two-parameter sigmoid $\sigma(a \cdot \mathrm{logit}(p) + b)$, fit by logistic regression directly on the TCGA out-of-fold predictions with no resampling to CPTAC's prevalence, then applied unchanged to CPTAC. This operation uses no CPTAC information at all, aggregate or per-patient, and is the label-free baseline against which the two prevalence-informed operations are compared.
\end{enumerate}
For each operation we report the Brier score \citep{brier1950verification,gneiting2007proper} and expected calibration error (ECE) \citep{naeini2015obtaining,guo2017calibration}, which lets us separate the backbone effect from the classifier-head effect under cohort shift. ECE uses the standard confidence-based form for a binary classifier: the confidence is $\max(p,1-p)$, correctness is judged at the 0.5 threshold, confidences are placed in 10 equal-width bins over $[0.5,1]$, and empty bins are skipped; the same bins are used for every model and cohort. We also report balanced accuracy, to detect whether raw predictions are systematically skewed toward the models with the highest raw specificity. Note that the TCGA out-of-fold predictions used to fit the recalibration are also those on which we report internal ECE, so internal ECE is not an independent evaluation of the recalibration.

\textbf{Class-conditional conformal prediction.} We construct class-conditional (Mondrian) conformal prediction sets \citep{vovk2005algorithmic,vovk2012conditional,angelopoulos2023conformal} at $\alpha\in\{0.10,0.05\}$. The nonconformity score for class $c$ is $1-\hat{p}(c\mid x)$. For each class, we sort the scores of the true class on the TCGA out-of-fold predictions ($n_c=174$) and take the $\lceil (n_c+1)(1-\alpha)\rceil$-th smallest as that class's threshold; a CPTAC patient's prediction set contains every class whose score falls below its threshold. We report per-class and marginal empirical coverage on CPTAC, with exact Clopper--Pearson intervals \citep{clopper1934confidence}, together with the mean set size and the share of empty, singleton, and two-class sets.

This procedure differs from textbook split conformal prediction in two ways, so we treat its coverage as an empirical property and claim no finite-sample guarantee. First, the calibration scores are cross-validated out-of-fold predictions averaged over five seeds, not scores from a single fitted model on a held-out calibration split; each patient is scored only by models that did not train on it, but the scores come from different fitted models. Second, the CPTAC scores come from a different ensemble (25 best-epoch checkpoints, Section~\ref{sec:cptac-protocol}) than the calibration scores. On top of this, TCGA and CPTAC are not exchangeable, so the coverage we report on CPTAC is an empirical property of this cohort, estimated with only 12 ILC patients, and the ILC coverage estimate is highly uncertain.

\textbf{Selective prediction.} We use the confidence max(p, 1-p) to rank CPTAC predictions and report a coverage curve for AUROC \cite{geifman_selective_2017}: as the least confident cases are withheld, we recompute AUROC on the retained cases, at coverages from 0.50 to 1.00 in steps of 0.05. This curve is descriptive and uses CPTAC labels only for evaluation. We also report one operating point chosen without CPTAC: the confidence threshold is the 20th percentile of the TCGA out-of-fold confidences, applied unchanged to CPTAC. We use this as a descriptive assessment of confidence-based selective discrimination, i.e.\ whether withholding lower-confidence predictions improves discrimination among retained cases; it does not by itself establish the quality of the uncertainty estimates or clinical utility. All results are described in Section~\ref{sec:results}.

\section{Experiments and Results}
\label{sec:results}
With our experiments on TCGA-BRCA, the pathology foundation models reach patient-level AUROC 0.930--0.939 with their best heads, against 0.828 for ResNet-18 (Table~\ref{tab:discrimination} with all the 44 configurations in Appendix~\ref{app:full-head}). The selected heads (best internal TCGA AUROC) are GAT-MIL for UNI2-h, attention for Virchow2 and Phikon-v2, and GAT-SVM for ResNet-18, and within UNI2-h and Virchow2 the attention, MIL, GAT, and GAT-MIL heads lie within about $0.01$ of one another. Our zero-shot LLM baseline, a prompted Qwen$2.5$-$0.5$B-Instruct, stays near chance on both cohorts (Appendix \ref{app:start-llm}). 
ResNet-18's AUROC is higher on CPTAC than on TCGA (0.867 vs.\ 0.828), but the TCGA value lies inside the CPTAC 95\% CI (Table~\ref{tab:discrimination}).
\FloatBarrier
\subsection{Cohort and evaluation overview}
Table \ref{tab:cohort-overview} summarizes both cohorts and Table \ref{tab:backbones-41} (Appendix~\ref{app:start-llm}) the four backbones.

\begin{table}[t]
\caption{Cohort composition and evaluation protocol. TCGA-BRCA is the balanced development cohort used for cross-validated training and architecture selection; CPTAC-BRCA is the independently collected external cohort, evaluated zero-shot (no retraining, no threshold tuning, no CPTAC-informed model selection) once models are frozen from TCGA training.}
\label{tab:cohort-overview}
\centering
\small
\begin{tabular}{@{}p{0.13\textwidth}p{0.18\textwidth}p{0.3\textwidth}p{0.3\textwidth}@{}}
\toprule
Cohort & Role & $N$ (class split) & Protocol \\
\midrule
TCGA-BRCA & Development (train + CV) & 348 (174 ILC / 174 IDC), balanced by construction; 20 tissue-source sites, all containing both classes & Site-grouped 5-fold CV $\times$ 5 seeds; patient-level bootstrap 95\% CI (2{,}000 resamples) \\
\addlinespace
CPTAC-BRCA & External validation (zero-shot) & 106 (94 IDC / 12 ILC), observed prevalence $\sim$88.7\% IDC & Zero-shot: frozen TCGA-trained models, no retraining, no threshold tuning \\
\bottomrule
\end{tabular}
\end{table}

\FloatBarrier

\subsection{External discrimination under cohort shift}
Table \ref{tab:discrimination} reports internal and external discrimination for the five pipelines.
\label{sec:cptac-results}

\begin{table}[t]
\centering
\caption{Discrimination and raw Brier score, internal (TCGA, out-of-fold, $n=348$) and external (CPTAC, zero-shot, $n=106$). Point estimates; CPTAC 95\% CI from a patient-level bootstrap. $^\dagger$Selected head. Phikon-v2 is not evaluated on CPTAC (Section~\ref{sec:preprocessing}).}
\label{tab:discrimination}
\small
\setlength{\tabcolsep}{4pt}
\begin{tabular}{llcccc}
\toprule
& & \multicolumn{2}{c}{AUROC} & \multicolumn{2}{c}{Brier (raw)} \\
\cmidrule(lr){3-4}\cmidrule(lr){5-6}
Backbone & Head & TCGA & CPTAC [95\% CI] & TCGA & CPTAC \\
\midrule
UNI2-h & attention & 0.929 & 0.924 [0.855, 0.977] & \textit{0.109} & \textit{0.266} \\
UNI2-h & GAT-MIL$^\dagger$ & 0.939 & 0.914 [0.838, 0.972] & \textit{0.101} & \textit{0.323} \\
Virchow2 & attention$^\dagger$ & 0.938 & 0.893 [0.774, 0.991] & \textbf{0.099} & \textbf{0.108} \\
Virchow2 & GAT-MIL & 0.938 & 0.881 [0.755, 0.982] & \textbf{0.103} & \textbf{0.102} \\
ResNet-18 & GAT-SVM$^\dagger$ & 0.828 & 0.867 [0.760, 0.954] & 0.178 & 0.171 \\
Phikon-v2 & attention$^\dagger$ & 0.930 & n/a & 0.118 & n/a \\
\bottomrule
\end{tabular}
\end{table}
External AUROC is 0.881--0.924 for the four foundation-model pipelines, against 0.929--0.939 internally, with wide intervals reflecting the 12 ILC patients: the models still rank the new patients well; whether their probabilities can also be trusted is the subject of RQ2.


\subsection{Probability calibration under cohort shift}
\label{sec:cptac-calibration}
Table~\ref{tab:calibration} shows that the two post-hoc corrections do not rank consistently across backbones. Prevalence-aware Platt recalibration substantially outperforms the closed-form prior-odds correction for UNI2-h GAT-MIL (Brier $0.080$ vs.\ $0.118$; ECE $0.079$ vs.\ $0.099$), but underperforms it for both Virchow2 heads (Brier $0.075$--$0.082$ vs.\ $0.053$--$0.058$; ECE $0.085$--$0.096$ vs.\ $0.055$--$0.063$) and for UNI2-h attention (ECE $0.120$ vs.\ $0.085$). The label-free TCGA-only Platt recalibration does not substitute for either: it lowers raw Brier and ECE for both UNI2-h heads (Brier $0.207$--$0.229$, ECE $0.071$--$0.091$) but worsens both for Virchow2 (Brier $0.133$--$0.149$, ECE $0.193$--$0.256$) and slightly for ResNet-18. Its fitted slopes ($0.29$--$0.47$) shrink probabilities toward 0.5, which helps the over-confident UNI2-h outputs but hurts the already well-calibrated ones at CPTAC's $88.7$\% IDC prevalence.
Figure~\ref{fig:reliability} and Table~\ref{tab:calibration-brier-balacc} (Appendix~\ref{app:math}) give the corresponding reliability diagrams and balanced-accuracy shift: prior-odds adjustment, which reduces Brier score and ECE in these evaluations, comes at a balanced-accuracy cost for some pipelines -- Virchow2 GAT-MIL drops from $0.816$ to $0.734$ and ResNet-18 GAT-SVM from $0.758$ to $0.609$ -- because shifting the decision threshold toward the majority class trades ILC recall for IDC precision.  GAT-SVM's ``raw'' probabilities already include scikit-learn's internal sigmoid calibration (Appendix~\ref{app:start-llm}). For the third research question: only the corrections that know the new cohort's ILC/IDC mix lowered the Brier score for every model, and in practice that mix would
have to be estimated.
\begin{table}[t]
\centering
\caption{Calibration on CPTAC (n = 106) under the four operations of Section \ref{sec:calibration}, with in-distribution TCGA ECE for reference. Lower is better for both ECE and Brier.}
\label{tab:calibration}
\small
\begin{tabular}{llccccccccc}
\toprule
& & \multicolumn{4}{c}{Brier (CPTAC)} & \multicolumn{4}{c}{ECE} \\
\cmidrule(lr){3-6}\cmidrule(lr){7-11}
Backbone & Head & raw & \shortstack{prior-\\odds} & \shortstack{prev.-\\aware\\Platt} &  \shortstack{TCGA-\\only} & TCGA & raw & \shortstack{prior-\\odds} & \shortstack{prev.-\\aware\\Platt} & \shortstack{TCGA-\\only} \\
\midrule
UNI2-h & attention & 0.266 & 0.076 & 0.084 &  0.229 & 0.089 & 0.158 & 0.085 & 0.120 & 0.071\\
UNI2-h & GAT-MIL & 0.323 & 0.118 & 0.080 & 0.207 & 0.088 & 0.251 & 0.099 & 0.079 & 0.091 \\
Virchow2 & attention & 0.108 & 0.053 & 0.075 & 0.133 & 0.069 & 0.069 & 0.055 & 0.085 & 0.193 \\
Virchow2 & GAT-MIL & 0.102 & 0.058 & 0.082 & 0.149 & 0.088 & 0.091 & 0.063 & 0.096 & 0.256\\
ResNet-18 & GAT-SVM & 0.171 & 0.076 & 0.082 & 0.176 & 0.114 & 0.091 & 0.055 & 0.056 & 0.116 \\
\bottomrule
\end{tabular}
\end{table}


\subsection{Conformal prediction and empirical coverage}
At a nominal 90\% level, TCGA-calibrated class-conditional sets cover 0.894--0.947 of
CPTAC IDC cases for Virchow2 and ResNet-18, but only 0.574--0.649 for UNI2-h (Table~\ref{tab:conformal});
this is not a stable backbone-level property, however, as an independently re-extracted
tile-selection pipeline drops Virchow2 \texttt{attention}'s IDC coverage to $0.691$ while
leaving \texttt{GAT-MIL}'s coverage near its original value (Appendix~\ref{app:tile-selection}, Table~\ref{tab:tier2-coverage}). ILC coverage ranges from 0.750 to 1.000, but its intervals are very wide with 12 patients and do not support class-specific conclusions. At the 95\% level, IDC coverage rises to 0.915--1.000 for all pipelines. Appendix \ref{app:full-head} gives the full empty/singleton/both-class breakdown.
\begin{table}[t]
\centering
\caption{Empirical class-conditional conformal coverage on CPTAC at $\alpha=0.10$ (nominal 90\% per class), calibrated on TCGA out-of-fold predictions. Exact Clopper--Pearson 95\% CIs. No finite-sample guarantee applies (Section~\ref{sec:calibration}).}
\label{tab:conformal}
\small
\begin{tabular}{llccc}
\toprule
Backbone & Head & ILC coverage ($n=12$) & IDC coverage ($n=94$) & Mean set size \\
\midrule
UNI2-h & attention & 1.000 [0.735, 1.000] & 0.649 [0.544, 0.745] & 1.42 \\
UNI2-h & GAT-MIL & 1.000 [0.735, 1.000] & 0.574 [0.468, 0.676] & 1.11 \\
Virchow2 & attention & 0.833 [0.516, 0.979] & 0.894 [0.813, 0.948] & 1.19 \\
Virchow2 & GAT-MIL & 0.750 [0.428, 0.945] & 0.947 [0.880, 0.983] & 1.23 \\
ResNet-18 & GAT-SVM & 1.000 [0.735, 1.000] & 0.947 [0.880, 0.983] & 1.77 \\
\bottomrule
\end{tabular}
\end{table}

\subsection{Selective prediction: AUROC versus coverage}
Withholding the least confident CPTAC predictions raises AUROC at every coverage from 50\% to 95\% for Virchow2 and ResNet-18, reaching 0.972--0.984 for Virchow2 and 0.950 for ResNet-18 at 50\% coverage (Figure~\ref{fig:selective}, Appendix~\ref{app:selectivepred-curve}). For UNI2-h it does not: at 50\% coverage, AUROC is 0.879 for attention and 0.853 for GAT-MIL, below their full-cohort values of 0.924 and 0.914. The threshold fixed on TCGA shows the same split: it retains 35--43 CPTAC
patients for Virchow2 with AUROC $0.980$--$0.986$ and 73 patients for ResNet-18 GAT-SVM with AUROC $0.917$, but only $8$ patients for UNI2-h attention (AUROC unstable at this count), far fewer than any other pipeline, consistent with its confidences falling mostly below the TCGA threshold under shift; UNI2-h GAT-MIL retains a similar number to Virchow2 ($45$) but with lower AUROC ($0.857$). Under this raw-confidence ranking both classes are always retained, so AUROC stays defined at every coverage (95\% bootstrap CI at 50\% coverage: [0.763, 0.960] for UNI2-h attention, [0.947, 1.000] for Virchow2 attention). Ranking patients by prevalence-corrected rather than raw confidence sharpens this backbone dependence: the most-confident $50$--$60$\% of CPTAC contains no ILC patient for UNI2-h attention under either correction and for UNI2-h GAT-MIL under prevalence-aware Platt recalibration, so AUROC is undefined there (only one true class is retained); this does not happen for Virchow2 or ResNet-18 (balanced-accuracy details in Appendix~\ref{app:selectivepred-curve}). For RQ2: reliability does not follow discrimination; UNI2-h, the best external ranker, is the least reliable on calibration, coverage, and abstention.
\subsection{Sensitivity and ablation analyses}
\label{sec:ablation-results}
Two ablation grids at $n=348$ leave the conclusions unchanged (Appendix~\ref{app:full-svm}). Across batch sizes of 1, 4, 8, and 16 patients, each head's TCGA AUROC varies by at most 0.03. Across SVM kernels, linear, RBF, and sigmoid kernels give similar AUROC for UNI2-h ($0.882$--$0.888$), while the polynomial kernel is lower (0.839).

Re-running all five pipelines end to end with a diversity-aware tile selection (Appendix~\ref{app:tile-selection}) moves external AUROC by at most \textbf{0.016}, yet drops Virchow2 attention's IDC coverage from \textbf{$0.894$ to $0.691$}, a decline that persists on slides whose decoder did not change. Because this re-extraction also changed the reader for 50 CPTAC slides, UNI2-h's Brier improvement, which is concentrated in those slides, cannot be attributed to tile selection alone (reader-stratified results in Appendix~\ref{app:cptac-decoding}). For RQ4: two systems with the same AUROC can differ in how far their confidence can be trusted, so image processing must be held fixed and reported in any external evaluation.
\section{Discussion}
\label{sec:discussion}
\textbf{Discrimination and reliability can diverge (RQ1--RQ2, C1).} Frozen pathology foundation-model features lose little AUROC on CPTAC, yet the probabilities behind that ranking do not transport equally. UNI2-h keeps an external AUROC of \textbf{$0.914$--$0.924$} while its Brier score rises \textbf{$2.4$- to $3.2$-fold} and its \textbf{ECE $1.8$- to $2.9$-fold}, missed entirely by AUROC alone. Virchow2 shows the opposite pattern, with somewhat lower external AUROC but stable calibration. For Virchow2 and ResNet-18, confidence-based selective prediction yields a more discriminable retained subset, though this is not evidence of calibrated per-patient uncertainty or clinical benefit; for UNI2-h, withholding its least confident cases does not.

\textbf{Recalibration depends on target-cohort information (RQ3, C2).} The prior-odds adjustment, which uses only CPTAC's aggregate prevalence, removes most of the raw Brier increase, consistent with a large part of the degradation coming from the change from a balanced development cohort to an 89\% IDC external cohort. It does not show that prevalence is the only cause: the adjustment assumes unchanged class-conditional score distributions, and the different behavior of UNI2-h and Virchow2 under the same prevalence change leaves room for acquisition or site effects and for pipeline differences between the cohorts (Section~\ref{sec:limitations}), which our design cannot separate. The label-free tier helped UNI2-h but worsened Virchow2 and, slightly, ResNet-18, so the corrections that lowered the Brier score for every pipeline relied on the receiving cohort's aggregate prevalence.

\textbf{Reliability depends on the complete pipeline (RQ4, C3).} 
Coverage failure is not a stable backbone property: under a different tile selection, Virchow2 attention's IDC coverage drops toward the under-coverage seen for UNI2-h (Section~\ref{sec:ablation-results}), while UNI2-h's Brier gains there cannot be separated from the accompanying decoder change. We do not know why UNI2-h fails under the original pipeline; plausible drivers are cohort-specific acquisition shift in its representations or the cohorts' unequal tile sampling (Section~\ref{sec:limitations}), worth testing directly.


\textbf{Implications for clinical decision support.} An external AUROC alone cannot establish whether a model's probabilities are suitable for decision support: a system that keeps its ranking but is miscalibrated can
give a misleading impression of diagnostic confidence, and here the backbone with the strongest external discrimination showed the largest degradation in raw calibration and IDC coverage in the original pipeline. Calibration checks can expose this, and conformal and selective prediction offer ways to represent uncertainty
and refer cases for review, but they do not establish clinical safety. Our coverage is measured empirically on 106 patients, only 12 of them ILC, rather than guaranteed for a receiving population, and prevalence-informed recalibration needs a reliable estimate of that population's class mix and can lower sensitivity to ILC. The study therefore provides an evaluation framework for finding reliability problems and deployment trade-offs, not evidence that these systems are ready for clinical use.
\subsection{Limitations and Future Work}
\label{sec:limitations}
We evaluate the transfer of the TCGA-trained models to CPTAC, not whether the whole development procedure would reproduce on another cohort. \emph{Sample size.} CPTAC is one external cohort with only 12 ILC patients, so external ILC sensitivity and ILC coverage are imprecise and per-class results do not generalize beyond it. \emph{Protocol.} Labels in both cohorts come from clinical fields, not expert re-review. Heads were selected on the folds whose AUROC we report, so internal results are optimistic
\citep{varma2006bias}. TCGA and CPTAC predictions differ in ensemble size and, for all five matched pipelines, in checkpoint epoch (Section~4.3), so TCGA-to-CPTAC calibration differences may reflect these protocol differences as well as cohort shift. A third ablation grid exists only for an $n = 109$ pilot (Appendices~\ref{app:extra-ablations} and \ref{app:extra-experiments-sgd-failure}). Weight initialization was not seeded, and model-revision pinning was not active during TCGA feature extraction. \emph{Backbones and tiles.} Only two backbones (UNI2-h, Virchow2) are compared externally, too few to tell whether UNI2-h's
degradation is typical; Phikon-v2 is excluded for pretraining overlap. Our tile selection has a confirmed spatial-sampling limitation (tissue-fraction saturation) that is unequal across cohorts (91.1\% of TCGA vs.\ 57.5\% of CPTAC slides; Appendix~\ref{app:tile-selection}), so part of any TCGA-to-CPTAC difference may
reflect tile sampling; the diversity-aware alternative does not resolve this and itself shifts calibration and coverage. \emph{Decoding.} CPTAC slides are decoded by two readers (OpenSlide for 50, our custom reader for 56; Appendix~\ref{app:cptac-decoding}) without a numerical parity check, and the custom reader handled 53 of 94 IDC but only 3 of 12 ILC slides, so reader and class are partly confounded (reader-stratified results in Appendix~\ref{app:cptac-decoding}).

\emph{In future work,} we will address these limitations in three directions. First, reproducibility and generalizability: we will rerun all pipelines with the full seeding now in our released code, with repeated runs, and add larger multi-institutional cohorts with more ILC patients, expert-adjudicated labels, and matched checkpoint epochs, reporting pooled and cohort-stratified results because patients cluster within institutions. Second, spatial modeling: our GAT graph links tiles by coordinates alone, so nearby tiles from separate tissue fragments can become neighbors; we will test fragment-aware, multi-scale tissue graphs and spatially representative tile sampling. Third, domain robustness: we will separate biological signal
from staining, scanner, and decoding variation with domain-robust representations and reader parity checks, and assess calibration separately, including estimating the target prevalence without labels \citep{saerens2002adjusting}, since robust features do not guarantee calibrated probabilities. Prospective studies are needed to show whether uncertainty-based referral improves diagnosis.

\section{Conclusion}

\label{sec:conclusion}
We asked a simple question: when a model trained on breast cancer slides from one source (TCGA-BRCA) is used on slides from another (CPTAC-BRCA), do its ability to distinguish ILC from IDC and the trustworthiness of its
confidence carry over together? In our setting they did not. The models still ranked patients well, but trust in their confidence did not follow: UNI2-h, the best ranker, had the least accurate raw probabilities and the poorest IDC coverage. A correction that needs no information about the new patients did not work consistently, and the corrections that helped every model needed the new cohort's ILC/IDC mix and could make ILC easier to miss. Changing how tissue tiles were picked, together with how slides were read, changed that trust while leaving AUROC almost unchanged. Distinguishing cancer types is therefore not the same as giving answers that can be trusted: trust must be checked for the whole system, on the patients it will actually serve. 

\clearpage  
\midlacknowledgments{We thank Professor Carlee Joe-Wong and Professor Assane Gueye for their continued encouragement and guidance, and, Pamely ZANTOU and Choukouriyah Arinloye for valuable feedback on this work. This work used the TCGA-BRCA \cite{noauthor_breast_2026} and CPTAC-BRCA \cite{krug2020cptac} cohorts, made available through the NCI Genomic Data Commons and NCI Imaging Data Commons \cite{fedorov2021idc} respectively; we thank the patients and investigators who contributed to both resources. We thank the maintainers of UNI2-h, Phikon-v2, and Virchow2 for releasing these models for non-commercial academic research. Compute for this work was supported by CMU Africa / Upanzi Network.}

\bibliography{midl-pathology-bibiliography}

\appendix

\section{Full architecture and implementation diagrams}
\label{app:start-llm}

\begin{table}[ht]
\caption{Backbone architectures evaluated. Params and embedding dim as reported by each model's own release; pretraining-corpus overlap is the basis for Phikon-v2's internal-comparison caveat and its CPTAC exclusion.}
\label{tab:backbones-41}
\centering
\begin{tabular}{@{}lp{0.3\textwidth}llp{0.3\textwidth}@{}}
\toprule
Backbone & Architecture & Params & Embed.\ dim & Pretraining corpus \\
\midrule
baseline\_cnn & ResNet-18 \citep{he2016deep} & 11.7M & 512 & ImageNet-1k (not histology) \\
UNI2-h & ViT-H/14 \citep{chen_towards_2024} & 681M & 1536 & Proprietary, multi-institutional \\
Phikon-v2 & ViT-L/16 \citep{filiot_phikon-v2_2024} & $\sim$0.3B & 1024 & PANCAN-XL (incl.\ TCGA, CPTAC) \\
Virchow2 & ViT-H/14 \citep{dosovitskiy2021image,zimmermann_virchow2_2024} & 632M & 2560\textsuperscript{*} & 3.1M WSIs, multi-institutional (proprietary) \\
\bottomrule
\end{tabular}
\\[2pt]
\footnotesize\textsuperscript{*}Concatenated class token (1280) + mean-pooled patch tokens (1280).
\end{table}


\begin{figure}[ht]
  \centering
  \includegraphics[width=\linewidth]{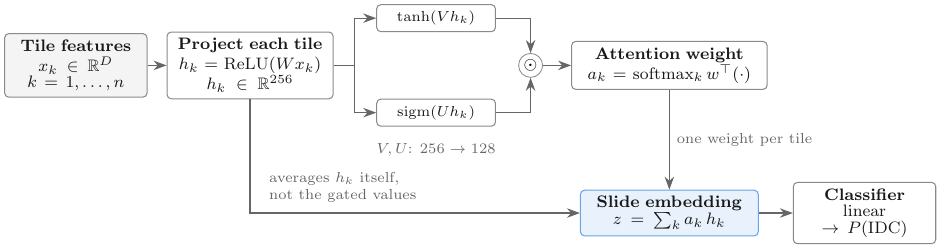}
  \caption{Gated-attention MIL head \citep{ilse2018attention}. Each tile feature $x_k$ is
  first projected to $h_k \in \mathbb{R}^{256}$; a tanh/sigmoid gate (attention
  dimension 128) gives one softmax-normalized weight $a_k$ per tile, and the
  slide embedding $z$ averages the projected features $h_k$ (not the gated
  values) with these weights before a linear classifier outputs $P(\mathrm{IDC})$.}
  \label{fig:gated-attention}
\end{figure}

\begin{figure}[ht]
  \centering
  \includegraphics[width=\linewidth]{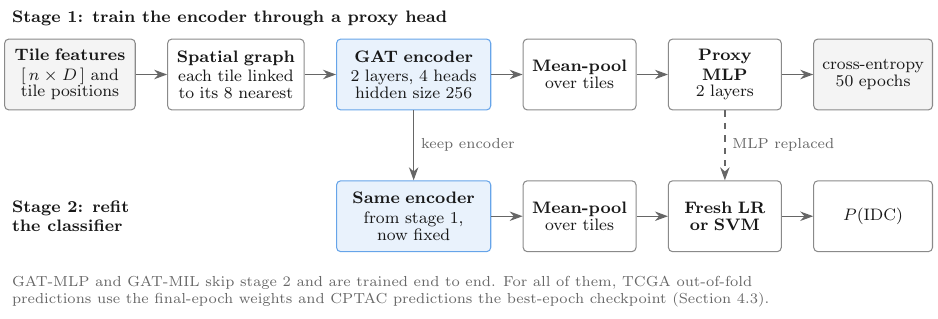}
  \caption{GAT$\to$LR/SVM composites are trained in two stages. Stage~1 trains
  the GAT encoder end to end through a differentiable proxy (mean-pool and a
  2-layer MLP); stage~2 discards the MLP and fits a fresh LR or SVM on the
  encoder's mean-pooled output. GAT-MLP and GAT-MIL are trained end to end.}
  \label{fig:gat-composite}
\end{figure}
\begin{figure}[ht]
  \centering
  \includegraphics[width=0.78\linewidth]{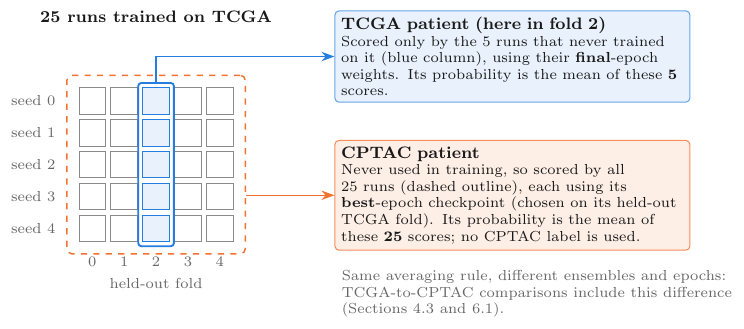}
  \caption{How each patient's probability is formed. Site-grouped 5-fold
  cross-validation over 5 seeds gives 25 TCGA-trained runs. A TCGA patient is
  scored by the 5 runs that held out its fold (final-epoch weights); a CPTAC
  patient, never used in training, is scored by all 25 runs (best-epoch
  checkpoints). Both use an unweighted mean, but the ensembles differ
  (Section~4.3).}
  \label{fig:zero-shot}
\end{figure}

\label{app:arch_head_llm}
\subsection{Architecture and model ablations}
For each of the four backbones (Section~\ref{sec:preprocessing}), we evaluated 11 classifier-head families, each run once at a single default hyperparameter configuration (50 epochs, Adam \citep{kingma2015adam}, learning rate $3\times10^{-4}$, dropout 0.25, no scheduler unless noted per head in our released configurations):
(1) logistic regression \citep{cox1958regression} (scikit-learn \citep{pedregosa2011scikit}, L2 penalty, $C=1$, at most 2{,}000 iterations) and
(2) SVM \citep{cortes1995svm} (scikit-learn, RBF kernel and $C=1$ in this primary sweep; four kernels including RBF are compared in a separate ablation grid, Appendix~\ref{app:full-svm}, Table~\ref{tab:svmkernel-ablation-full}) on mean-pooled tile features, standardized (zero mean, unit variance) before fitting; probabilities come from \texttt{sklearn.calibration.CalibratedClassifierCV} wrapping the SVM (\texttt{ensemble=False}, default sigmoid/Platt method, internally 5-fold cross-validated), not \texttt{SVC}'s own \texttt{probability=True} option (deprecated in recent scikit-learn releases);
(3) a small multilayer perceptron (MLP) \citep{rumelhart1986learning} (one hidden layer of width 256, on mean-pooled features);
(4) gated-attention MIL \citep{ilse2018attention} (attention dimension 128);
(5) plain (ungated) attention pooling \citep{ilse2018attention} (same attention dimension);
(6) graph attention (GAT) \citep{velickovic2018graph} over a spatial $k$-NN tile graph built from physical tile coordinates ($k=8$ neighbors, 2 layers, 4 attention heads, hidden dimension 256). The graph is a plain symmetric $k$-NN graph in coordinate space with no fragment constraint, so tiles from separate tissue fragments that lie close together can become neighbors;

(7--10) four GAT composites, in which the same GAT backbone feeds an LR, SVM, MLP, or MIL final classifier. Because logistic regression and SVM cannot be trained end to end with a GAT backbone, for these two composites we first train a differentiable proxy: the same GAT backbone feeding a small 2-layer MLP head with cross-entropy loss for the full 50 epochs. We then discard only the proxy's MLP head, mean-pool the \emph{trained} GAT backbone's per-tile output into a single patient embedding, and fit a fresh LR or SVM on it. The GAT-MLP and GAT-MIL composites, by contrast, are trained fully end to end with no proxy or two-stage handoff; and (11) the zero-shot LLM baseline described below.
This gives 4 $\times$ 11 = 44 configurations, plus a sign-vote control derived from each LLM run with no additional training, reported alongside the LLM baseline in Appendix~\ref{app:start-llm}

For each backbone, we designate its single highest-AUROC head as that backbone's entry in the primary comparison of Section~\ref{sec:results}. This choice was made \emph{before} any CPTAC evaluation or ablation and was never revisited after seeing external results. Because the head is selected on the same internal folds on which its AUROC is reported, the internal estimate for the selected head is optimistically biased \citep{varma2006bias}; we therefore treat internal results as a model-selection summary, not an unbiased estimate of generalization, and rely on the locked CPTAC evaluation for an independent check (see Limitations, Section~\ref{sec:limitations}).

\textbf{Exploratory LLM baseline.} Separately, we explored an open question from this project's research plan: whether a small language model can usefully aggregate foundation-model-derived signals without being trained itself. We tested this with one concrete, cheap, and auditable procedure. Each patient's tile bag is first mean-pooled to one feature vector. On the training fold only, we rank feature dimensions by the magnitude of the difference between the IDC mean and the ILC mean (a simple mean-difference criterion, with no $t$-test or AUROC ranking), keep the top 8, and record each dimension's sign. For a held-out patient, each of these 8 dimensions is converted to a $z$-score against the training population's mean and standard deviation, then multiplied by that dimension's sign, so a positive value always points toward IDC. These 8 signed $z$-scores are given as text to a small local instruction-tuned model, Qwen2.5-0.5B-Instruct \citep{yang2024qwen25}, which runs without any external API cost and is prompted to return a label and a 0--100 confidence. We parse this into a continuous $P(\mathrm{IDC})$ as $\mathrm{confidence}/100$ (or its complement if the label is ILC), defaulting to $0.5$ if parsing fails. The sign-vote control removes the LLM: it predicts IDC when $\mathrm{mean}(\mathrm{signs} > 0) \geq 0.5$ over the same 8 signed values, a single hard $\{0,1\}$ prediction with ties rounding toward IDC. AUROC over a two-valued prediction is still well defined (scikit-learn's \texttt{roc\_auc\_score} handles tied scores by mid-rank averaging), and it is the number we report. We report this baseline as an explicit negative-result test, not a competitive method, and repeat it unchanged for the CPTAC zero-shot check (Section~\ref{sec:results}). On CPTAC, both LLM runs stay at or below chance (UNI2-h 0.444 [0.306, 0.601], Virchow2 0.456 [0.289, 0.613]), consistent with their near-chance TCGA-internal AUROC. The sign-vote control differs by backbone: it stays at chance for UNI2-h (0.495 [0.484, 0.500]) but reaches 0.635 [0.484, 0.786] for Virchow2 -- the hard sign-vote
outperforming its own soft LLM-confidence version specifically for Virchow2, though still well short of the frozen-feature heads' discrimination.
\subsection{GAT-SVM description}
\label{app:desc-gat-svm-result}
GAT-SVM's raw probabilities differ from the torch-trained heads' in one respect worth noting:
\texttt{scikit-learn}'s \texttt{CalibratedClassifierCV} wraps its SVM decision function in a 5-fold-internal sigmoid (Platt) calibration already (Appendix~\ref{app:arch_head_llm}), so its ``raw'' CPTAC numbers in Table~\ref{tab:calibration} reflect one layer of calibration before any of this section's four operations are applied, unlike the neural heads' raw logits.
\label{app:ablations}

\section{Full classifier-head performance matrix}
\label{app:full-head}

\begin{table}[ht]
\caption{The ranking between UNI2-h's \texttt{attention} and \texttt{gat\_mil} heads reverses between $n=109$ (\texttt{attention} $0.919 >$ \texttt{gat\_mil} $0.894$) and $n=348$ (\texttt{gat\_mil} $0.939 >$ \texttt{attention} $0.929$); both gaps are within $\sim$0.01-0.03 AUROC and should not be read as a stable backbone-head preference at either scale.}
\label{tab:gat-attention-scale}
\centering
\begin{tabular}{lcc}
\toprule
Head & $n=109$ AUROC & $n=348$ AUROC \\
\midrule
attention & 0.919 & 0.929 \\
mil       & 0.917 & 0.930 \\
gat       & 0.904 & 0.938 \\
gat\_mil  & 0.894 & 0.939 \\
\bottomrule
\end{tabular}
\end{table}


\begin{table}[ht]
\caption{Patient-level AUROC by classifier head and backbone, $n=348$. Bold: each backbone's best head. Ties at 3 decimal places are broken by lower cross-seed
variance; see Appendix~\ref{app:arch_head_llm} for per-seed values.}
\label{tab:internal-discrimination}
\centering
\begin{tabular}{lcccc}
\toprule
Head & baseline\_cnn & UNI2-h & Phikon-v2 & Virchow2 \\
\midrule
attention        & 0.791 & 0.929 & \textbf{0.930} & \textbf{0.938} \\
GAT               & 0.796 & 0.938 & 0.895 & 0.926 \\
GAT-LR           & 0.820 & 0.919 & 0.883 & 0.925 \\
GAT-MIL          & 0.816 & \textbf{0.939} & 0.890 & 0.938 \\
GAT-MLP          & 0.822 & 0.910 & 0.882 & 0.925 \\
GAT-SVM          & \textbf{0.828} & 0.913 & 0.862 & 0.922 \\
LLM (zero-shot)   & 0.580 & 0.578 & 0.552 & 0.551 \\
LR                & 0.767 & 0.894 & 0.851 & 0.893 \\
MIL               & 0.810 & 0.930 & 0.926 & 0.936 \\
MLP               & 0.781 & 0.891 & 0.871 & 0.887 \\
SVM               & 0.763 & 0.884 & 0.882 & 0.880 \\
\bottomrule
\end{tabular}
\end{table}

\begin{table}[ht]
\centering
\caption{Conformal prediction-set composition on CPTAC at $\alpha=0.10$
(nominal 90\% per class). \texttt{Empty}: no class included. \texttt{Both}:
both classes included (uninformative). \texttt{Singleton IDC}/\texttt{ILC}:
exactly one class included.}
\begin{tabular}{lrrrr}
\toprule
Backbone / Head & Empty & Both & Singleton IDC & Singleton ILC \\
\midrule
UNI2-h attention      & 0.000 & 0.425 & 0.151 & 0.425 \\
UNI2-h GAT-MIL        & 0.000 & 0.113 & 0.396 & 0.491 \\
Virchow2 attention    & 0.000 & 0.189 & 0.632 & 0.179 \\
Virchow2 GAT-MIL      & 0.000 & 0.226 & 0.642 & 0.132 \\
ResNet-18 GAT-SVM     & 0.000 & 0.774 & 0.132 & 0.094 \\
\bottomrule
\end{tabular}
\label{tab:conformal-set-composition}
\end{table}
\FloatBarrier
\subsection{Visual summary of the main results}
\begin{figure}[ht]
  \centering
  \includegraphics[width=\linewidth]{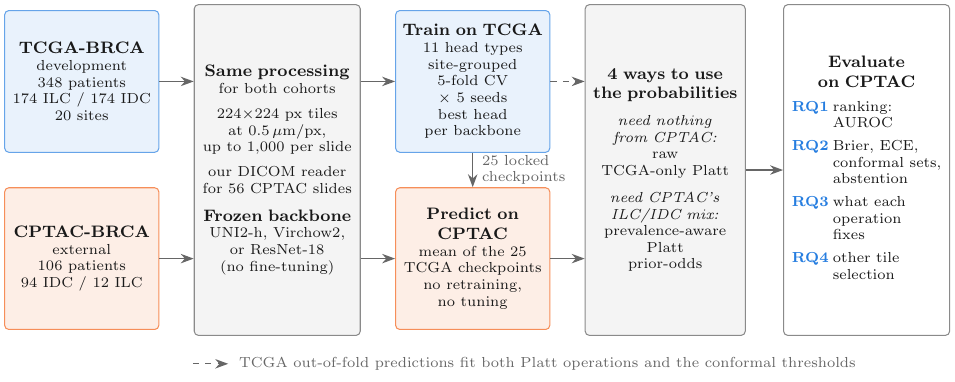}
  \caption{Study overview. Both cohorts go through the same tiling and frozen
  backbones; heads are trained only on TCGA and applied unchanged to CPTAC;
  CPTAC probabilities are then evaluated as they are and after three
  corrections, two of which use CPTAC's ILC/IDC mix. RQ1--RQ4 mark where each
  research question is answered.}
  \label{fig:overview}
\end{figure}

\begin{figure}[ht]
  \centering
  \includegraphics[width=0.9\linewidth]{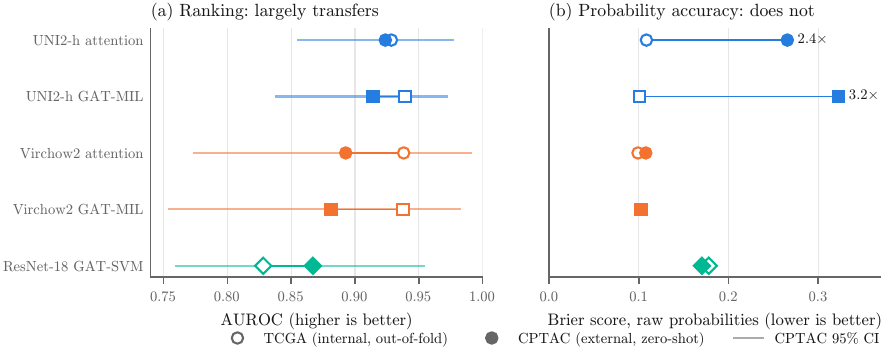}
  \caption{Ranking versus probability accuracy, TCGA (open) to CPTAC (filled).
  (a) AUROC changes little; every TCGA value lies inside its CPTAC 95\% CI.
  (b) Raw Brier score rises 2.4- and 3.2-fold for the two UNI2-h heads and
  barely moves for Virchow2 and ResNet-18.}
  \label{fig:disc-vs-rel}
\end{figure}

\begin{figure}[ht]
  \centering
  \includegraphics[width=\linewidth]{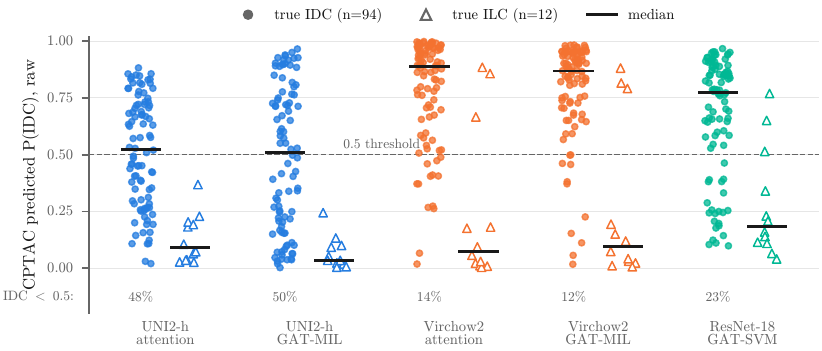}
  \caption{Raw CPTAC $P(\mathrm{IDC})$ for every patient, by true class
  (lines: medians). Under UNI2-h, 48--50\% of IDC patients fall below 0.5
  (12--23\% for the other pipelines), consistent with its high Brier score, its
  low IDC conformal coverage, and the gain from a prior-odds shift toward IDC.}
  \label{fig:prob-dist}
\end{figure}

\begin{figure}[ht]
  \centering
  \includegraphics[width=\linewidth]{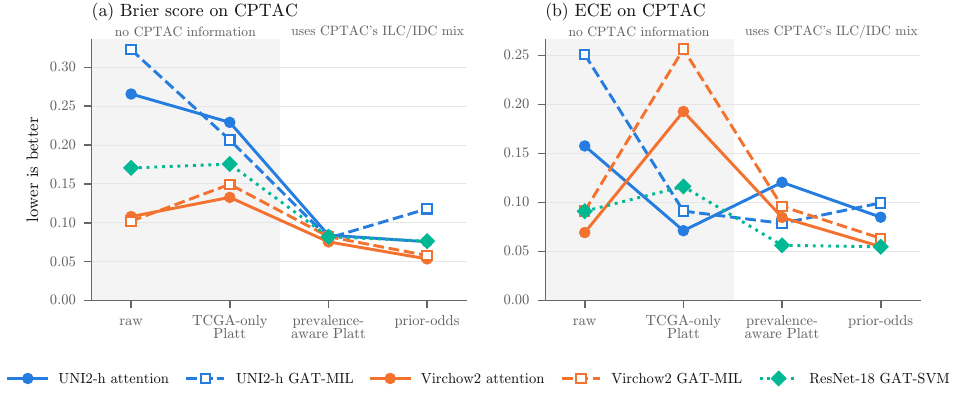}
  \caption{Brier score and ECE on CPTAC under the four probability operations,
  grouped by what each needs from CPTAC. TCGA-only Platt helps UNI2-h but hurts
  Virchow2; the two operations that use CPTAC's ILC/IDC mix lower the Brier
  score for every pipeline (values in Table~3).}
  \label{fig:recal-ops}
\end{figure}

\begin{figure}[ht]
  \centering
  \includegraphics[width=\linewidth]{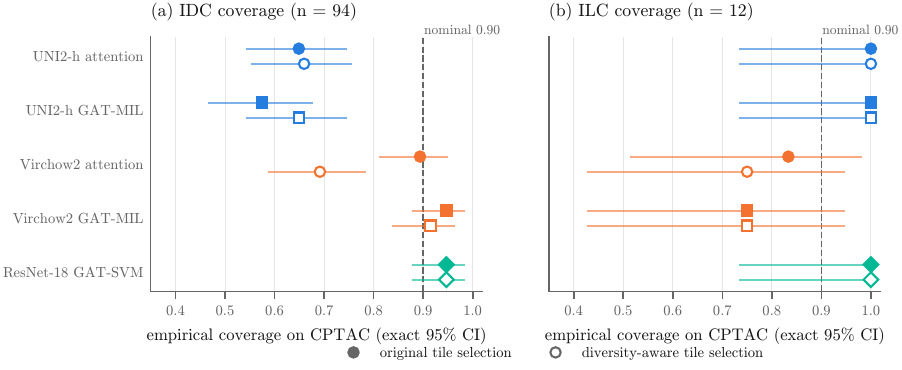}
  \caption{Empirical class-conditional conformal coverage on CPTAC at nominal
  90\%, with exact 95\% intervals, for the original (filled) and
  diversity-aware (open) tile selection. UNI2-h IDC coverage is far below
  nominal in both; Virchow2 attention drops from 0.894 to 0.691 when only tile
  selection and decoding change. ILC intervals are wide with 12 patients.
  Coverage is measured, not guaranteed, under cohort shift.}
  \label{fig:conformal}
\end{figure}
\subsection{Selective-prediction curve}
Under prevalence-corrected confidence ranking, balanced accuracy for every pipeline falls to near chance at low coverage: the same IDC-leaning trade-off the prior-odds correction makes at full coverage (Section~\ref{sec:cptac-calibration})
extends to the selective-prediction setting.
\label{app:selectivepred-curve}
\begin{figure}[ht]
  \centering
  \includegraphics[width=0.9\linewidth]{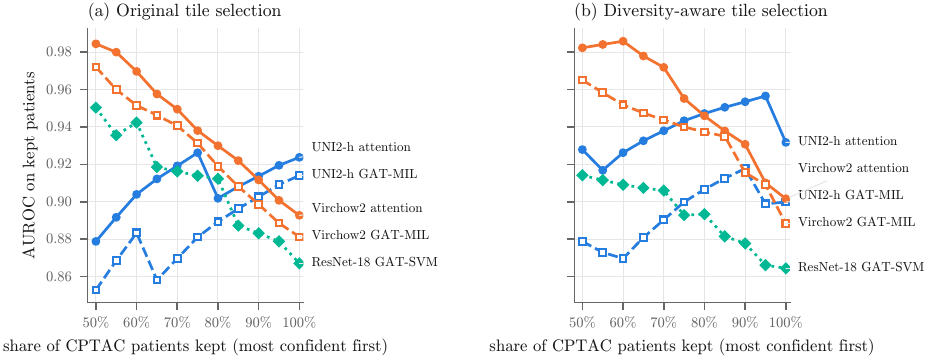}
  \caption{Selective prediction on CPTAC: AUROC among the most confident
  patients as less confident ones are set aside, under (a) the original and
  (b) the diversity-aware tile selection. Keeping only confident cases helps
  Virchow2 and ResNet-18 but lowers AUROC for both UNI2-h heads in (a).}
  \label{fig:selective}
\end{figure}

\newpage
\section{Full batch-size and SVM-kernel ablations}

\begin{longtable}{llrrrr}
\caption{Full batch-size ablation. Single run per configuration.} \label{tab:batchsize-ablation-full} \\
\toprule
Backbone & Head & Batch size & AUROC & Bal.\ Acc.\ & Brier \\
\midrule
\endfirsthead
\toprule
Backbone & Head & Batch size & AUROC & Bal.\ Acc.\ & Brier \\
\midrule
\endhead
\texttt{ResNet-18} & \texttt{attention} & 1 & 0.8028 & 0.7450 & 0.2007 \\
\texttt{ResNet-18} & \texttt{attention} & 4 & 0.8011 & 0.7300 & 0.1992 \\
\texttt{ResNet-18} & \texttt{attention} & 8 & 0.8025 & 0.7196 & 0.1913 \\
\texttt{ResNet-18} & \texttt{attention} & 16 & 0.7977 & 0.7391 & 0.1971 \\
\texttt{ResNet-18} & \texttt{GAT} & 1 & 0.8035 & 0.7363 & 0.1960 \\
\texttt{ResNet-18} & \texttt{GAT} & 4 & 0.7969 & 0.7389 & 0.2023 \\
\texttt{ResNet-18} & \texttt{GAT} & 8 & 0.8110 & 0.7330 & 0.2001 \\
\texttt{ResNet-18} & \texttt{GAT} & 16 & 0.8116 & 0.7391 & 0.2007 \\
\texttt{ResNet-18} & \texttt{GAT-MIL} & 1 & 0.7950 & 0.7474 & 0.1945 \\
\texttt{ResNet-18} & \texttt{GAT-MIL} & 4 & 0.8169 & 0.7529 & 0.1833 \\
\texttt{ResNet-18} & \texttt{GAT-MIL} & 8 & 0.8153 & 0.7531 & 0.1893 \\
\texttt{ResNet-18} & \texttt{GAT-MIL} & 16 & 0.8225 & 0.7644 & 0.1819 \\
\texttt{ResNet-18} & \texttt{GAT\_MLP} & 1 & 0.8128 & 0.7471 & 0.1785 \\
\texttt{ResNet-18} & \texttt{GAT\_MLP} & 4 & 0.8241 & 0.7613 & 0.1834 \\
\texttt{ResNet-18} & \texttt{GAT\_MLP} & 8 & 0.8124 & 0.7499 & 0.1911 \\
\texttt{ResNet-18} & \texttt{GAT\_MLP} & 16 & 0.8132 & 0.7674 & 0.1819 \\
\texttt{ResNet-18} & \texttt{MIL} & 1 & 0.8151 & 0.7504 & 0.1855 \\
\texttt{ResNet-18} & \texttt{MIL} & 4 & 0.8032 & 0.7417 & 0.2000 \\
\texttt{ResNet-18} & \texttt{MIL} & 8 & 0.8152 & 0.7482 & 0.1858 \\
\texttt{ResNet-18} & \texttt{MIL} & 16 & 0.8146 & 0.7705 & 0.1867 \\
\texttt{ResNet-18} & \texttt{MLP} & 1 & 0.7786 & 0.7221 & 0.1983 \\
\texttt{ResNet-18} & \texttt{MLP} & 4 & 0.7858 & 0.7447 & 0.1939 \\
\texttt{ResNet-18} & \texttt{MLP} & 8 & 0.7839 & 0.7391 & 0.1944 \\
\texttt{ResNet-18} & \texttt{MLP} & 16 & 0.7913 & 0.7505 & 0.1902 \\
\texttt{UNI2-h} & \texttt{attention} & 1 & 0.9309 & 0.8736 & 0.1059 \\
\texttt{UNI2-h} & \texttt{attention} & 4 & 0.9235 & 0.8503 & 0.1237 \\
\texttt{UNI2-h} & \texttt{attention} & 8 & 0.9299 & 0.8707 & 0.1207 \\
\texttt{UNI2-h} & \texttt{attention} & 16 & 0.9296 & 0.8620 & 0.1200 \\
\texttt{UNI2-h} & \texttt{GAT} & 1 & 0.9309 & 0.8621 & 0.1102 \\
\texttt{UNI2-h} & \texttt{GAT} & 4 & 0.9256 & 0.8562 & 0.1201 \\
\texttt{UNI2-h} & \texttt{GAT} & 8 & 0.9260 & 0.8506 & 0.1207 \\
\texttt{UNI2-h} & \texttt{GAT} & 16 & 0.9274 & 0.8538 & 0.1212 \\
\texttt{UNI2-h} & \texttt{GAT-MIL} & 1 & 0.9253 & 0.8737 & 0.1070 \\
\texttt{UNI2-h} & \texttt{GAT-MIL} & 4 & 0.9281 & 0.8421 & 0.1220 \\
\texttt{UNI2-h} & \texttt{GAT-MIL} & 8 & 0.9277 & 0.8594 & 0.1185 \\
\texttt{UNI2-h} & \texttt{GAT-MIL} & 16 & 0.9231 & 0.8510 & 0.1269 \\
\texttt{UNI2-h} & \texttt{GAT\_MLP} & 1 & 0.9204 & 0.8508 & 0.1183 \\
\texttt{UNI2-h} & \texttt{GAT\_MLP} & 4 & 0.9196 & 0.8421 & 0.1313 \\
\texttt{UNI2-h} & \texttt{GAT\_MLP} & 8 & 0.9169 & 0.8334 & 0.1348 \\
\texttt{UNI2-h} & \texttt{GAT\_MLP} & 16 & 0.9126 & 0.8363 & 0.1375 \\
\texttt{UNI2-h} & \texttt{MIL} & 1 & 0.9414 & 0.8707 & 0.1024 \\
\texttt{UNI2-h} & \texttt{MIL} & 4 & 0.9279 & 0.8533 & 0.1178 \\
\texttt{UNI2-h} & \texttt{MIL} & 8 & 0.9265 & 0.8445 & 0.1200 \\
\texttt{UNI2-h} & \texttt{MIL} & 16 & 0.9245 & 0.8563 & 0.1251 \\
\texttt{UNI2-h} & \texttt{MLP} & 1 & 0.8830 & 0.8106 & 0.1593 \\
\texttt{UNI2-h} & \texttt{MLP} & 4 & 0.8856 & 0.7991 & 0.1644 \\
\texttt{UNI2-h} & \texttt{MLP} & 8 & 0.8927 & 0.8104 & 0.1590 \\
\texttt{UNI2-h} & \texttt{MLP} & 16 & 0.8949 & 0.8159 & 0.1597 \\
\bottomrule
\end{longtable}

\label{app:full-svm}
\begin{table}[ht]
\centering
\caption{Full SVM-kernel ablation. Single run per configuration.}
\label{tab:svmkernel-ablation-full}
\begin{tabular}{llrrr}
\toprule
Backbone & Kernel & AUROC & Bal.\ Acc.\ & Brier \\
\midrule
\texttt{ResNet-18} & linear & 0.7166 & 0.6816 & 0.2162 \\
\texttt{ResNet-18} & poly & 0.7222 & 0.6664 & 0.2216 \\
\texttt{ResNet-18} & rbf & 0.7628 & 0.6814 & 0.2012 \\
\texttt{ResNet-18} & sigmoid & 0.7746 & 0.7090 & 0.1953 \\
\texttt{UNI2-h} & linear & 0.8881 & 0.8219 & 0.1347 \\
\texttt{UNI2-h} & poly & 0.8393 & 0.7753 & 0.1821 \\
\texttt{UNI2-h} & rbf & 0.8842 & 0.7955 & 0.1390 \\
\texttt{UNI2-h} & sigmoid & 0.8817 & 0.8014 & 0.1390 \\
\bottomrule
\end{tabular}
\end{table}

\section{Extra Ablations}
\label{app:extra-ablations}

\begin{table}[ht]
\caption{Dropout-grid ablation, summarized ($n=18$ configs per cell, $n=109$ pilot cohort). SGD collapses to near-chance specifically for \texttt{ResNet-18} + \texttt{MLP}; every other backbone/head cell is only mildly affected or unaffected by the optimizer choice (Appendix ~\ref{sec:extra-experiments-sgd-failure}).}
\label{tab:dropout-grid-summary}
\centering
\begin{tabular}{llcccc}
\toprule
Backbone & Head & Optimizer & AUROC mean & AUROC min & AUROC max \\
\midrule
\texttt{ResNet-18} & \texttt{MIL} & Adam & 0.688 & 0.664 & 0.718 \\
\texttt{ResNet-18} & \texttt{MIL} & SGD  & 0.716 & 0.676 & 0.759 \\
\texttt{ResNet-18} & \texttt{MLP} & Adam & 0.747 & 0.726 & 0.762 \\
\texttt{ResNet-18} & \texttt{MLP} & SGD  & \textbf{0.477} & \textbf{0.430} & \textbf{0.573} \\
\texttt{UNI2-h} & \texttt{MIL} & Adam & 0.915 & 0.907 & 0.920 \\
\texttt{UNI2-h} & \texttt{MIL} & SGD  & 0.909 & 0.900 & 0.919 \\
\texttt{UNI2-h} & \texttt{MLP} & Adam & 0.892 & 0.888 & 0.895 \\
\texttt{UNI2-h} & \texttt{MLP} & SGD  & 0.869 & 0.851 & 0.891 \\
\bottomrule
\end{tabular}
\end{table}

\clearpage 
\begin{longtable}{llccllccc}
\caption{Full dropout $\times$ epochs $\times$ optimizer $\times$ scheduler ablation grid, $n=109$ pilot cohort. Single run per configuration, not repeated across seeds/folds (unlike the primary architecture sweep). See Appendix~\ref{sec:extra-experiments-sgd-failure} for the SGD-failure pattern this grid reveals.} \label{tab:dropout-grid-full} \\
\toprule
Backbone & Head & Dropout & Epochs & Optimizer & Scheduler & AUROC & Bal.\ Acc.\ & Brier \\
\midrule
\endfirsthead
\toprule
Backbone & Head & Dropout & Epochs & Optimizer & Scheduler & AUROC & Bal.\ Acc.\ & Brier \\
\midrule
\endhead
\texttt{ResNet-18} & \texttt{MIL} & 0.1 & 50 & Adam & cosine & 0.6782 & 0.6422 & 0.2778 \\
\texttt{ResNet-18} & \texttt{MIL} & 0.1 & 50 & Adam & step & 0.6915 & 0.6787 & 0.2733 \\
\texttt{ResNet-18} & \texttt{MIL} & 0.1 & 100 & Adam & cosine & 0.6807 & 0.6691 & 0.2817 \\
\texttt{ResNet-18} & \texttt{MIL} & 0.1 & 100 & Adam & step & 0.6643 & 0.6517 & 0.2950 \\
\texttt{ResNet-18} & \texttt{MIL} & 0.1 & 150 & Adam & cosine & 0.6941 & 0.6782 & 0.2753 \\
\texttt{ResNet-18} & \texttt{MIL} & 0.1 & 150 & Adam & step & 0.6739 & 0.6239 & 0.2981 \\
\texttt{ResNet-18} & \texttt{MIL} & 0.2 & 50 & Adam & cosine & 0.6893 & 0.6599 & 0.2805 \\
\texttt{ResNet-18} & \texttt{MIL} & 0.2 & 50 & Adam & step & 0.6919 & 0.6411 & 0.2792 \\
\texttt{ResNet-18} & \texttt{MIL} & 0.2 & 100 & Adam & cosine & 0.6806 & 0.6777 & 0.2795 \\
\texttt{ResNet-18} & \texttt{MIL} & 0.2 & 100 & Adam & step & 0.6879 & 0.6885 & 0.2814 \\
\texttt{ResNet-18} & \texttt{MIL} & 0.2 & 150 & Adam & cosine & 0.6847 & 0.6701 & 0.2854 \\
\texttt{ResNet-18} & \texttt{MIL} & 0.2 & 150 & Adam & step & 0.6920 & 0.6699 & 0.2760 \\
\texttt{ResNet-18} & \texttt{MIL} & 0.3 & 50 & Adam & cosine & 0.6779 & 0.6325 & 0.2807 \\
\texttt{ResNet-18} & \texttt{MIL} & 0.3 & 50 & Adam & step & 0.7021 & 0.6968 & 0.2699 \\
\texttt{ResNet-18} & \texttt{MIL} & 0.3 & 100 & Adam & cosine & 0.6934 & 0.6880 & 0.2783 \\
\texttt{ResNet-18} & \texttt{MIL} & 0.3 & 100 & Adam & step & 0.7176 & 0.6689 & 0.2638 \\
\texttt{ResNet-18} & \texttt{MIL} & 0.3 & 150 & Adam & cosine & 0.6884 & 0.6594 & 0.2821 \\
\texttt{ResNet-18} & \texttt{MIL} & 0.3 & 150 & Adam & step & 0.6937 & 0.6511 & 0.2820 \\
\texttt{ResNet-18} & \texttt{MIL} & 0.1 & 50 & SGD & cosine & 0.7110 & 0.6772 & 0.2336 \\
\texttt{ResNet-18} & \texttt{MIL} & 0.1 & 50 & SGD & step & 0.7126 & 0.6404 & 0.2215 \\
\texttt{ResNet-18} & \texttt{MIL} & 0.1 & 100 & SGD & cosine & 0.6891 & 0.6505 & 0.2525 \\
\texttt{ResNet-18} & \texttt{MIL} & 0.1 & 100 & SGD & step & 0.7327 & 0.6771 & 0.2391 \\
\texttt{ResNet-18} & \texttt{MIL} & 0.1 & 150 & SGD & cosine & 0.7201 & 0.6683 & 0.2415 \\
\texttt{ResNet-18} & \texttt{MIL} & 0.1 & 150 & SGD & step & 0.7279 & 0.6404 & 0.2609 \\
\texttt{ResNet-18} & \texttt{MIL} & 0.2 & 50 & SGD & cosine & 0.7420 & 0.6779 & 0.2158 \\
\texttt{ResNet-18} & \texttt{MIL} & 0.2 & 50 & SGD & step & 0.7051 & 0.6492 & 0.2237 \\
\texttt{ResNet-18} & \texttt{MIL} & 0.2 & 100 & SGD & cosine & 0.7320 & 0.7130 & 0.2287 \\
\texttt{ResNet-18} & \texttt{MIL} & 0.2 & 100 & SGD & step & 0.7170 & 0.6402 & 0.2689 \\
\texttt{ResNet-18} & \texttt{MIL} & 0.2 & 150 & SGD & cosine & 0.6862 & 0.6399 & 0.2545 \\
\texttt{ResNet-18} & \texttt{MIL} & 0.2 & 150 & SGD & step & 0.7591 & 0.6775 & 0.2267 \\
\texttt{ResNet-18} & \texttt{MIL} & 0.3 & 50 & SGD & cosine & 0.7367 & 0.6606 & 0.2183 \\
\texttt{ResNet-18} & \texttt{MIL} & 0.3 & 50 & SGD & step & 0.7003 & 0.6497 & 0.2241 \\
\texttt{ResNet-18} & \texttt{MIL} & 0.3 & 100 & SGD & cosine & 0.6925 & 0.5761 & 0.2500 \\
\texttt{ResNet-18} & \texttt{MIL} & 0.3 & 100 & SGD & step & 0.7281 & 0.6582 & 0.2336 \\
\texttt{ResNet-18} & \texttt{MIL} & 0.3 & 150 & SGD & cosine & 0.6756 & 0.6301 & 0.2566 \\
\texttt{ResNet-18} & \texttt{MIL} & 0.3 & 150 & SGD & step & 0.7217 & 0.6229 & 0.2533 \\
\texttt{ResNet-18} & \texttt{MLP} & 0.1 & 50 & Adam & cosine & 0.7616 & 0.7052 & 0.2078 \\
\texttt{ResNet-18} & \texttt{MLP} & 0.1 & 50 & Adam & step & 0.7542 & 0.6962 & 0.2107 \\
\texttt{ResNet-18} & \texttt{MLP} & 0.1 & 100 & Adam & cosine & 0.7351 & 0.7059 & 0.2258 \\
\texttt{ResNet-18} & \texttt{MLP} & 0.1 & 100 & Adam & step & 0.7415 & 0.7062 & 0.2196 \\
\texttt{ResNet-18} & \texttt{MLP} & 0.1 & 150 & Adam & cosine & 0.7288 & 0.6684 & 0.2388 \\
\texttt{ResNet-18} & \texttt{MLP} & 0.1 & 150 & Adam & step & 0.7433 & 0.7148 & 0.2189 \\
\texttt{ResNet-18} & \texttt{MLP} & 0.2 & 50 & Adam & cosine & 0.7610 & 0.6768 & 0.2083 \\
\texttt{ResNet-18} & \texttt{MLP} & 0.2 & 50 & Adam & step & 0.7552 & 0.7056 & 0.2096 \\
\texttt{ResNet-18} & \texttt{MLP} & 0.2 & 100 & Adam & cosine & 0.7398 & 0.6971 & 0.2222 \\
\texttt{ResNet-18} & \texttt{MLP} & 0.2 & 100 & Adam & step & 0.7495 & 0.7150 & 0.2147 \\
\texttt{ResNet-18} & \texttt{MLP} & 0.2 & 150 & Adam & cosine & 0.7260 & 0.6869 & 0.2373 \\
\texttt{ResNet-18} & \texttt{MLP} & 0.2 & 150 & Adam & step & 0.7486 & 0.7242 & 0.2166 \\
\texttt{ResNet-18} & \texttt{MLP} & 0.3 & 50 & Adam & cosine & 0.7623 & 0.6768 & 0.2070 \\
\texttt{ResNet-18} & \texttt{MLP} & 0.3 & 50 & Adam & step & 0.7593 & 0.6965 & 0.2097 \\
\texttt{ResNet-18} & \texttt{MLP} & 0.3 & 100 & Adam & cosine & 0.7466 & 0.7150 & 0.2190 \\
\texttt{ResNet-18} & \texttt{MLP} & 0.3 & 100 & Adam & step & 0.7539 & 0.7239 & 0.2124 \\
\texttt{ResNet-18} & \texttt{MLP} & 0.3 & 150 & Adam & cosine & 0.7308 & 0.6870 & 0.2324 \\
\texttt{ResNet-18} & \texttt{MLP} & 0.3 & 150 & Adam & step & 0.7509 & 0.7242 & 0.2146 \\
\texttt{ResNet-18} & \texttt{MLP} & 0.1 & 50 & SGD & cosine & 0.4401 & 0.4906 & 0.2605 \\
\texttt{ResNet-18} & \texttt{MLP} & 0.1 & 50 & SGD & step & 0.4688 & 0.4906 & 0.2597 \\
\texttt{ResNet-18} & \texttt{MLP} & 0.1 & 100 & SGD & cosine & 0.4360 & 0.4906 & 0.2589 \\
\texttt{ResNet-18} & \texttt{MLP} & 0.1 & 100 & SGD & step & 0.5556 & 0.5467 & 0.2505 \\
\texttt{ResNet-18} & \texttt{MLP} & 0.1 & 150 & SGD & cosine & 0.4855 & 0.4997 & 0.2547 \\
\texttt{ResNet-18} & \texttt{MLP} & 0.1 & 150 & SGD & step & 0.4461 & 0.4906 & 0.2573 \\
\texttt{ResNet-18} & \texttt{MLP} & 0.2 & 50 & SGD & cosine & 0.4742 & 0.4997 & 0.2551 \\
\texttt{ResNet-18} & \texttt{MLP} & 0.2 & 50 & SGD & step & 0.4844 & 0.5092 & 0.2545 \\
\texttt{ResNet-18} & \texttt{MLP} & 0.2 & 100 & SGD & cosine & 0.4328 & 0.4906 & 0.2592 \\
\texttt{ResNet-18} & \texttt{MLP} & 0.2 & 100 & SGD & step & 0.5734 & 0.5274 & 0.2523 \\
\texttt{ResNet-18} & \texttt{MLP} & 0.2 & 150 & SGD & cosine & 0.4878 & 0.5092 & 0.2547 \\
\texttt{ResNet-18} & \texttt{MLP} & 0.2 & 150 & SGD & step & 0.4856 & 0.4997 & 0.2549 \\
\texttt{ResNet-18} & \texttt{MLP} & 0.3 & 50 & SGD & cosine & 0.4299 & 0.4906 & 0.2574 \\
\texttt{ResNet-18} & \texttt{MLP} & 0.3 & 50 & SGD & step & 0.5011 & 0.5272 & 0.2550 \\
\texttt{ResNet-18} & \texttt{MLP} & 0.3 & 100 & SGD & cosine & 0.4901 & 0.5086 & 0.2545 \\
\texttt{ResNet-18} & \texttt{MLP} & 0.3 & 100 & SGD & step & 0.4404 & 0.4906 & 0.2575 \\
\texttt{ResNet-18} & \texttt{MLP} & 0.3 & 150 & SGD & cosine & 0.4749 & 0.4997 & 0.2549 \\
\texttt{ResNet-18} & \texttt{MLP} & 0.3 & 150 & SGD & step & 0.4880 & 0.5181 & 0.2545 \\
\texttt{UNI2-h} & \texttt{MIL} & 0.1 & 50 & Adam & cosine & 0.9192 & 0.8349 & 0.1264 \\
\texttt{UNI2-h} & \texttt{MIL} & 0.1 & 50 & Adam & step & 0.9182 & 0.8256 & 0.1265 \\
\texttt{UNI2-h} & \texttt{MIL} & 0.1 & 100 & Adam & cosine & 0.9132 & 0.8166 & 0.1310 \\
\texttt{UNI2-h} & \texttt{MIL} & 0.1 & 100 & Adam & step & 0.9163 & 0.8256 & 0.1278 \\
\texttt{UNI2-h} & \texttt{MIL} & 0.1 & 150 & Adam & cosine & 0.9185 & 0.8260 & 0.1325 \\
\texttt{UNI2-h} & \texttt{MIL} & 0.1 & 150 & Adam & step & 0.9111 & 0.8166 & 0.1313 \\
\texttt{UNI2-h} & \texttt{MIL} & 0.2 & 50 & Adam & cosine & 0.9162 & 0.8257 & 0.1239 \\
\texttt{UNI2-h} & \texttt{MIL} & 0.2 & 50 & Adam & step & 0.9196 & 0.8166 & 0.1267 \\
\texttt{UNI2-h} & \texttt{MIL} & 0.2 & 100 & Adam & cosine & 0.9132 & 0.8166 & 0.1315 \\
\texttt{UNI2-h} & \texttt{MIL} & 0.2 & 100 & Adam & step & 0.9148 & 0.8166 & 0.1278 \\
\texttt{UNI2-h} & \texttt{MIL} & 0.2 & 150 & Adam & cosine & 0.9086 & 0.8257 & 0.1364 \\
\texttt{UNI2-h} & \texttt{MIL} & 0.2 & 150 & Adam & step & 0.9113 & 0.8257 & 0.1317 \\
\texttt{UNI2-h} & \texttt{MIL} & 0.3 & 50 & Adam & cosine & 0.9195 & 0.8256 & 0.1245 \\
\texttt{UNI2-h} & \texttt{MIL} & 0.3 & 50 & Adam & step & 0.9185 & 0.8256 & 0.1261 \\
\texttt{UNI2-h} & \texttt{MIL} & 0.3 & 100 & Adam & cosine & 0.9129 & 0.8166 & 0.1297 \\
\texttt{UNI2-h} & \texttt{MIL} & 0.3 & 100 & Adam & step & 0.9165 & 0.8256 & 0.1228 \\
\texttt{UNI2-h} & \texttt{MIL} & 0.3 & 150 & Adam & cosine & 0.9069 & 0.8258 & 0.1318 \\
\texttt{UNI2-h} & \texttt{MIL} & 0.3 & 150 & Adam & step & 0.9098 & 0.8346 & 0.1278 \\
\texttt{UNI2-h} & \texttt{MIL} & 0.1 & 50 & SGD & cosine & 0.8996 & 0.8446 & 0.1305 \\
\texttt{UNI2-h} & \texttt{MIL} & 0.1 & 50 & SGD & step & 0.9194 & 0.8536 & 0.1145 \\
\texttt{UNI2-h} & \texttt{MIL} & 0.1 & 100 & SGD & cosine & 0.9075 & 0.8538 & 0.1224 \\
\texttt{UNI2-h} & \texttt{MIL} & 0.1 & 100 & SGD & step & 0.9036 & 0.8349 & 0.1310 \\
\texttt{UNI2-h} & \texttt{MIL} & 0.1 & 150 & SGD & cosine & 0.9136 & 0.8629 & 0.1230 \\
\texttt{UNI2-h} & \texttt{MIL} & 0.1 & 150 & SGD & step & 0.9124 & 0.8444 & 0.1291 \\
\texttt{UNI2-h} & \texttt{MIL} & 0.2 & 50 & SGD & cosine & 0.9068 & 0.8348 & 0.1241 \\
\texttt{UNI2-h} & \texttt{MIL} & 0.2 & 50 & SGD & step & 0.9135 & 0.8631 & 0.1223 \\
\texttt{UNI2-h} & \texttt{MIL} & 0.2 & 100 & SGD & cosine & 0.9116 & 0.8629 & 0.1183 \\
\texttt{UNI2-h} & \texttt{MIL} & 0.2 & 100 & SGD & step & 0.9012 & 0.8255 & 0.1320 \\
\texttt{UNI2-h} & \texttt{MIL} & 0.2 & 150 & SGD & cosine & 0.9159 & 0.8635 & 0.1210 \\
\texttt{UNI2-h} & \texttt{MIL} & 0.2 & 150 & SGD & step & 0.9025 & 0.8443 & 0.1310 \\
\texttt{UNI2-h} & \texttt{MIL} & 0.3 & 50 & SGD & cosine & 0.9108 & 0.8623 & 0.1190 \\
\texttt{UNI2-h} & \texttt{MIL} & 0.3 & 50 & SGD & step & 0.9093 & 0.8536 & 0.1215 \\
\texttt{UNI2-h} & \texttt{MIL} & 0.3 & 100 & SGD & cosine & 0.9130 & 0.8356 & 0.1178 \\
\texttt{UNI2-h} & \texttt{MIL} & 0.3 & 100 & SGD & step & 0.9095 & 0.8349 & 0.1239 \\
\texttt{UNI2-h} & \texttt{MIL} & 0.3 & 150 & SGD & cosine & 0.9039 & 0.8261 & 0.1298 \\
\texttt{UNI2-h} & \texttt{MIL} & 0.3 & 150 & SGD & step & 0.9133 & 0.8356 & 0.1254 \\
\texttt{UNI2-h} & \texttt{MLP} & 0.1 & 50 & Adam & cosine & 0.8898 & 0.7980 & 0.1466 \\
\texttt{UNI2-h} & \texttt{MLP} & 0.1 & 50 & Adam & step & 0.8924 & 0.7980 & 0.1459 \\
\texttt{UNI2-h} & \texttt{MLP} & 0.1 & 100 & Adam & cosine & 0.8922 & 0.7980 & 0.1473 \\
\texttt{UNI2-h} & \texttt{MLP} & 0.1 & 100 & Adam & step & 0.8925 & 0.7980 & 0.1474 \\
\texttt{UNI2-h} & \texttt{MLP} & 0.1 & 150 & Adam & cosine & 0.8933 & 0.7980 & 0.1511 \\
\texttt{UNI2-h} & \texttt{MLP} & 0.1 & 150 & Adam & step & 0.8952 & 0.7980 & 0.1453 \\
\texttt{UNI2-h} & \texttt{MLP} & 0.2 & 50 & Adam & cosine & 0.8911 & 0.7980 & 0.1455 \\
\texttt{UNI2-h} & \texttt{MLP} & 0.2 & 50 & Adam & step & 0.8921 & 0.7980 & 0.1470 \\
\texttt{UNI2-h} & \texttt{MLP} & 0.2 & 100 & Adam & cosine & 0.8946 & 0.7980 & 0.1471 \\
\texttt{UNI2-h} & \texttt{MLP} & 0.2 & 100 & Adam & step & 0.8935 & 0.7980 & 0.1463 \\
\texttt{UNI2-h} & \texttt{MLP} & 0.2 & 150 & Adam & cosine & 0.8947 & 0.7980 & 0.1487 \\
\texttt{UNI2-h} & \texttt{MLP} & 0.2 & 150 & Adam & step & 0.8929 & 0.7980 & 0.1480 \\
\texttt{UNI2-h} & \texttt{MLP} & 0.3 & 50 & Adam & cosine & 0.8878 & 0.7980 & 0.1473 \\
\texttt{UNI2-h} & \texttt{MLP} & 0.3 & 50 & Adam & step & 0.8894 & 0.7980 & 0.1473 \\
\texttt{UNI2-h} & \texttt{MLP} & 0.3 & 100 & Adam & cosine & 0.8915 & 0.7980 & 0.1490 \\
\texttt{UNI2-h} & \texttt{MLP} & 0.3 & 100 & Adam & step & 0.8925 & 0.7980 & 0.1452 \\
\texttt{UNI2-h} & \texttt{MLP} & 0.3 & 150 & Adam & cosine & 0.8926 & 0.7980 & 0.1497 \\
\texttt{UNI2-h} & \texttt{MLP} & 0.3 & 150 & Adam & step & 0.8915 & 0.7980 & 0.1485 \\
\texttt{UNI2-h} & \texttt{MLP} & 0.1 & 50 & SGD & cosine & 0.8609 & 0.7421 & 0.1760 \\
\texttt{UNI2-h} & \texttt{MLP} & 0.1 & 50 & SGD & step & 0.8508 & 0.7601 & 0.1738 \\
\texttt{UNI2-h} & \texttt{MLP} & 0.1 & 100 & SGD & cosine & 0.8717 & 0.7784 & 0.1747 \\
\texttt{UNI2-h} & \texttt{MLP} & 0.1 & 100 & SGD & step & 0.8695 & 0.7525 & 0.1717 \\
\texttt{UNI2-h} & \texttt{MLP} & 0.1 & 150 & SGD & cosine & 0.8910 & 0.7875 & 0.1585 \\
\texttt{UNI2-h} & \texttt{MLP} & 0.1 & 150 & SGD & step & 0.8677 & 0.7704 & 0.1736 \\
\texttt{UNI2-h} & \texttt{MLP} & 0.2 & 50 & SGD & cosine & 0.8714 & 0.7518 & 0.1646 \\
\texttt{UNI2-h} & \texttt{MLP} & 0.2 & 50 & SGD & step & 0.8699 & 0.7705 & 0.1621 \\
\texttt{UNI2-h} & \texttt{MLP} & 0.2 & 100 & SGD & cosine & 0.8623 & 0.7420 & 0.1805 \\
\texttt{UNI2-h} & \texttt{MLP} & 0.2 & 100 & SGD & step & 0.8731 & 0.7702 & 0.1634 \\
\texttt{UNI2-h} & \texttt{MLP} & 0.2 & 150 & SGD & cosine & 0.8653 & 0.7512 & 0.1702 \\
\texttt{UNI2-h} & \texttt{MLP} & 0.2 & 150 & SGD & step & 0.8686 & 0.7424 & 0.1745 \\
\texttt{UNI2-h} & \texttt{MLP} & 0.3 & 50 & SGD & cosine & 0.8706 & 0.7889 & 0.1539 \\
\texttt{UNI2-h} & \texttt{MLP} & 0.3 & 50 & SGD & step & 0.8561 & 0.7795 & 0.1567 \\
\texttt{UNI2-h} & \texttt{MLP} & 0.3 & 100 & SGD & cosine & 0.8739 & 0.7794 & 0.1606 \\
\texttt{UNI2-h} & \texttt{MLP} & 0.3 & 100 & SGD & step & 0.8694 & 0.8069 & 0.1522 \\
\texttt{UNI2-h} & \texttt{MLP} & 0.3 & 150 & SGD & cosine & 0.8809 & 0.7797 & 0.1521 \\
\texttt{UNI2-h} & \texttt{MLP} & 0.3 & 150 & SGD & step & 0.8712 & 0.7794 & 0.1504 \\
\bottomrule
\end{longtable}


\begin{table}[!ht]
\caption{Mean-probability ensembles of saved per-patient predictions vs.\ the best single configuration from the same grid, $n=109$ pilot cohort. Neither ensemble beats the best single model (Appendix~\ref{sec:extra-experiments-sgd-failure}).}
\label{tab:ensembling-results}
\centering
\small
\begin{tabular}{lcc}
\toprule
Configuration & AUROC & Brier \\
\midrule
Best single config (\texttt{UNI2-h\_MIL}, dropout 0.2, epochs 50, Adam, step) & \textbf{0.920} & 0.127 \\
Ensemble of 2 (\texttt{UNI2-h\_MIL} + \texttt{UNI2-h\_MLP}, both Adam/step) & 0.909 & 0.128 \\
Ensemble of 4 (\texttt{UNI2-h\_MIL} + 3$\times$\texttt{UNI2-h\_MLP} variants) & 0.900 & 0.140 \\
\bottomrule
\end{tabular}
\end{table}

\section{Mathematical derivations and proofs}

\label{app:math}
\noindent\textbf{Notation.} $Y \in \{0,1\}$ is the true class (1 = IDC, 0 = ILC, matching the paper's $P(\mathrm{IDC})$ convention). $X$ denotes a patient's tile-feature bag. $p(x) = P(Y{=}1 \mid X{=}x)$ is a trained classifier's predicted probability. $\pi = P(Y{=}1)$ denotes a class prior (subscripted $\mathrm{train}$/$\mathrm{test}$ for the regime it is computed under). $\mathrm{logit}(p) = \ln\frac{p}{1-p}$ and its inverse $\mathrm{logit}^{-1}(z) = \frac{1}{1+e^{-z}} = \sigma(z)$ (the sigmoid). $\odot$ is the elementwise (Hadamard) product.


\begin{definition}[Graph attention layer]
\label{def:gat}
For a tile graph with per-tile features $h_i$ and spatial $k$-nearest-neighbor edges, each GAT layer computes, per attention head, an unnormalized attention score between neighboring tiles $i,j$:
\begin{equation}
e_{ij} = \mathrm{LeakyReLU}\big(\mathrm{src}(W h_j) + \mathrm{dst}(W h_i)\big),
\end{equation}
where $W$ is a learned per-head linear projection and $\mathrm{src}(\cdot)$, $\mathrm{dst}(\cdot)$ are learned linear maps to a scalar (equivalently, dot products with learned vectors $a_{\mathrm{src}}$, $a_{\mathrm{dst}}$). Scores are softmax-normalized over tile $i$'s neighbors $\mathcal{N}(i)$:
\begin{equation}
\alpha_{ij} = \frac{\exp(e_{ij})}{\sum_{k \in \mathcal{N}(i)} \exp(e_{ik})},
\end{equation}
and the layer output is $h_i' = \sigma\big(\sum_{j \in \mathcal{N}(i)} \alpha_{ij} W h_j\big)$, concatenated or averaged across attention heads (4, in this work). A tile with no spatial neighbors (an isolated tissue fragment) receives an all-zero attention distribution, mapped to zero output rather than left undefined.
\end{definition}


\begin{definition}[Gated-attention MIL pooling \citep{ilse2018attention}]
\label{def:gated-mil}
For per-tile features $h_k$, $k = 1,\dots,n_{\mathrm{tiles}}$, let
\begin{equation}
a_k = \frac{\exp\big(w^\top(\tanh(V h_k^\top) \odot \mathrm{sigmoid}(U h_k^\top))\big)}{\sum_{l=1}^{n_{\mathrm{tiles}}} \exp\big(w^\top(\tanh(V h_l^\top) \odot \mathrm{sigmoid}(U h_l^\top))\big)},
\end{equation}
with learned $V$, $U$, $w$. The slide-level embedding is
\begin{equation}
z = \sum_{k=1}^{n_{\mathrm{tiles}}} a_k h_k.
\end{equation}
\textbf{Plain (ungated) attention pooling} is the special case dropping the sigmoid gate, using only $\tanh(V h_k^\top)$ in its place.
\end{definition}


\begin{proposition}[Logit-space prior-odds correction]
\label{prop:prior-odds}
Let $X$ be a feature vector and $Y \in \{0,1\}$ a class label. Suppose the class-conditional feature densities $f(x \mid Y{=}1)$ and
$f(x \mid Y{=}0)$ are identical under a training regime and a test regime
(the label-shift assumption: class-conditional feature distributions are
unchanged while the class prior differs; the marginal $P(X)$ may still
change as a consequence), with training prior $\pi_{\mathrm{train}} = P_{\mathrm{train}}(Y{=}1)$ and test prior $\pi_{\mathrm{test}} = P_{\mathrm{test}}(Y{=}1)$. 
Let $p$ be a classifier whose output equals the true training-regime posterior, $p(x) = P_{\mathrm{train}}(Y=1 \mid X=x)$ for every $x$ (a stronger condition than calibration, which only requires
$P_{\mathrm{train}}(Y=1 \mid p(X)=s) = s$). Then the correctly calibrated test-regime posterior $p_{\mathrm{adj}}(x) = P_{\mathrm{test}}(Y{=}1 \mid X{=}x)$ satisfies
\begin{equation}
\mathrm{logit}(p_{\mathrm{adj}}(x)) = \mathrm{logit}(p(x)) + \ln\frac{\pi_{\mathrm{test}}}{1-\pi_{\mathrm{test}}} - \ln\frac{\pi_{\mathrm{train}}}{1-\pi_{\mathrm{train}}}.
\end{equation}
\end{proposition}

\begin{proof}
By Bayes' rule under the training regime,
\begin{equation}
p(x) = \frac{\pi_{\mathrm{train}}\, f(x \mid 1)}{\pi_{\mathrm{train}}\, f(x \mid 1) + (1-\pi_{\mathrm{train}})\, f(x \mid 0)}.
\end{equation}
Rearranging for the likelihood ratio (valid wherever $f(x\mid 0) > 0$ and $0 < p(x) < 1$):
\begin{equation}
\frac{f(x \mid 1)}{f(x \mid 0)} = \frac{p(x)}{1-p(x)} \cdot \frac{1-\pi_{\mathrm{train}}}{\pi_{\mathrm{train}}}.
\label{eq:lr-recovered}
\end{equation}
By Bayes' rule under the test regime, using the \emph{same} likelihood ratio (by the label-shift assumption):
\begin{align}
p_{\mathrm{adj}}(x) &= \frac{\pi_{\mathrm{test}}\, f(x \mid 1)}{\pi_{\mathrm{test}}\, f(x \mid 1) + (1-\pi_{\mathrm{test}})\, f(x \mid 0)} \\
\Longrightarrow \quad \frac{p_{\mathrm{adj}}(x)}{1-p_{\mathrm{adj}}(x)} &= \frac{\pi_{\mathrm{test}}}{1-\pi_{\mathrm{test}}} \cdot \frac{f(x \mid 1)}{f(x \mid 0)}.
\end{align}
Substituting \eqref{eq:lr-recovered}:
\begin{equation}
\frac{p_{\mathrm{adj}}(x)}{1-p_{\mathrm{adj}}(x)} = \frac{\pi_{\mathrm{test}}}{1-\pi_{\mathrm{test}}} \cdot \frac{1-\pi_{\mathrm{train}}}{\pi_{\mathrm{train}}} \cdot \frac{p(x)}{1-p(x)}.
\end{equation}
Taking $\ln(\cdot)$ of both sides gives the claimed identity, since $\mathrm{logit}(q) = \ln\frac{q}{1-q}$ for any $q \in (0,1)$.
\end{proof}

\begin{corollary}[What the correction does and does not fix]
\label{cor:prior-odds-scope}
The correction in Proposition~\ref{prop:prior-odds} uses only the aggregate test-regime prior $\pi_{\mathrm{test}}$, not any individual test point's label. In this study, $\pi_{\mathrm{test}} = 94/106$ is computed from the CPTAC
labels; the correction still uses no per-patient information. It relies on label shift and on the training regime probabilities equaling the true posterior (the two hypotheses of Proposition \ref{prop:prior-odds}), which is stronger than calibration. In practice, the latter is at best approximately met: the models are not even perfectly calibrated (Table~\ref{tab:calibration} reports TCGA ECE of 0.069--0.114),
and $f(x \mid Y)$ may also differ between regimes (e.g.\ site, scanner, or staining differences). Residual miscalibration after correction may therefore reflect violations of label shift, source-cohort probabilities that differ from the true posterior, or finite-sample variability at $n = 106$; the observed improvement does not establish that prior mismatch was the sole source of the original degradation (Section~\ref{sec:cptac-calibration} reports this residual
gap).
\end{corollary}


\begin{definition}[Expected Calibration Error]
\label{def:ece}
For predictions with confidence $\mathrm{conf}(x) = \max(p(x), 1-p(x))$ and binary correctness $\mathrm{acc}(x) = \mathbb{1}[(p(x) \geq 0.5) = y]$, note that $\mathrm{conf}(x) \in [0.5, 1]$ by construction; partition $[0.5,1]$ into $B$ equal-width bins of width $0.5/B$ and let $B_b$ be the set of points whose confidence falls in bin $b$. The Expected Calibration Error is

\begin{equation}
\mathrm{ECE} = \sum_{b=1}^{B} \frac{|B_b|}{n} \left| \mathrm{acc}(B_b) - \mathrm{conf}(B_b) \right|,
\end{equation}
where $\mathrm{acc}(B_b)$ and $\mathrm{conf}(B_b)$ are bin $b$'s mean accuracy and mean confidence, $n = \sum_b |B_b|$, and empty bins are skipped. $\mathrm{ECE}=0$ iff every bin's mean confidence exactly equals its empirical accuracy; $B=10$ throughout this paper (bin width $0.05$).
\end{definition}


\begin{definition}[Clopper-Pearson exact binomial interval]
\citep{clopper1934confidence}
\label{def:clopper-pearson}
For $x$ successes out of $n$ i.i.d.\ Bernoulli($p$) trials, the exact $100(1-\alpha)\%$ confidence interval for $p$ is
\begin{equation}
\big[\,p_L,\ p_U\,\big] = \big[\,\mathrm{Beta}^{-1}(\alpha/2;\, x,\, n{-}x{+}1),\ \ \mathrm{Beta}^{-1}(1{-}\alpha/2;\, x{+}1,\, n{-}x)\,\big],
\end{equation}
where $\mathrm{Beta}^{-1}(q; a, b)$ is the $q$-quantile of a $\mathrm{Beta}(a,b)$ distribution, with $p_L := 0$ when $x{=}0$ and $p_U := 1$ when $x{=}n$.
\end{definition}

\begin{proposition}[Guaranteed coverage]
\label{prop:clopper-pearson-coverage}
For every true $p \in [0,1]$ and every $n$, the Clopper-Pearson interval (Definition~\ref{def:clopper-pearson}) satisfies $P(p_L \leq p \leq p_U) \geq 1-\alpha$, exactly (not asymptotically).
\end{proposition}

\begin{proof}[Proof sketch]
This follows from the identity relating the Binomial CDF to the regularized incomplete Beta function:
\begin{equation}
\sum_{k=0}^{x} \binom{n}{k} p^k (1-p)^{n-k} = 1 - F_{\mathrm{Beta}(x+1,\,n-x)}(p).
\end{equation}
Define $p_U(x)$ as the value of $p$ solving $P(X \leq x \mid p) = \alpha/2$ and $p_L(x)$ as the value solving $P(X \geq x \mid p) = \alpha/2$; both are well-defined via this Binomial-Beta duality (monotonicity of the Binomial CDF in $p$ guarantees a unique solution). A standard argument (\citealt{clopper1934confidence}; see also \citealt{vovk2005algorithmic} for the connection to conformal-style exact finite-sample guarantees) then shows $P(p \geq p_L(X)) \geq 1-\alpha/2$ and $P(p \leq p_U(X)) \geq 1-\alpha/2$ for every fixed true $p$, and a union bound over the two one-sided failure events gives the two-sided guarantee. Unlike a normal-approximation (Wald) interval, this holds exactly for every $n$, including the small-$n$, near-boundary regime (e.g.\ this paper's $n_{\mathrm{ILC}}=12$ CPTAC subgroup) where the normal approximation can badly undercover.
\end{proof}


\begin{definition}[Class-conditional split-conformal quantile]
\label{def:conformal-quantile}
For a calibration set of $n_c$ points of true class $c$ with nonconformity scores $s_i = 1 - \hat{p}(c \mid x_i)$, and miscoverage level $\alpha$, let
\begin{equation}
\hat{q}_c =
\begin{cases}
s_{(\lceil (n_c+1)(1-\alpha) \rceil)} & \text{if } \lceil (n_c+1)(1-\alpha) \rceil \leq n_c, \\
\infty & \text{otherwise,}
\end{cases}
\end{equation}
i.e.\ the $\lceil (n_c+1)(1-\alpha) \rceil$-th order statistic of $\{s_i\}$ when that rank does not exceed $n_c$; when it does, every class is included in the prediction set for that miscoverage level ($\hat{q}_c = \infty$ returns the full label set), rather than clipping
the rank to the finite ceiling $n_c$ -- these are two distinct cases, not interchangeable operations. 
A test point $x$ with predicted class-$c$ probability $\hat{p}(c \mid x)$ is included in class $c$'s prediction set iff $1 - \hat{p}(c \mid x) \leq \hat{q}_c$.
\end{definition}

\begin{theorem}[Class-conditional (Mondrian) split-conformal coverage]
\citep{vovk2005algorithmic, vovk2012conditional, angelopoulos2023conformal}
\label{thm:conformal-coverage}
Fix a class $c$ and a nonconformity score function $s(\cdot,\cdot)$ that does not depend on the calibration or test labels beyond what is used to compute the score itself (e.g.\ a classifier trained on data disjoint from the calibration set). Suppose the calibration points of class $c$, together with a test point conditional on the test point's true label being $c$, are exchangeable. Then, with $\hat{q}_c$ as in Definition~\ref{def:conformal-quantile} and $n_c \geq \lceil 1/\alpha \rceil - 1$,
\begin{equation}
P\big(1 - \hat{p}(c \mid X_{\mathrm{test}}) \leq \hat{q}_c \ \big|\ Y_{\mathrm{test}} = c\big) \geq 1-\alpha.
\end{equation}
\end{theorem}

\begin{proof}[Proof sketch]
Condition on $Y_{\mathrm{test}} = c$. By exchangeability, the $n_c + 1$ scores $\{s_1,\dots,s_{n_c}, s_{\mathrm{test}}\}$ (the $n_c$ class-$c$ calibration scores plus the test point's score) are themselves exchangeable, so every one of the $n_c+1$ possible rank positions of $s_{\mathrm{test}}$ among them is equally likely under any tie-breaking rule. The event $\{s_{\mathrm{test}} \leq \hat{q}_c\}$ holds whenever $s_{\mathrm{test}}$'s rank among all $n_c+1$ scores is at most $\lceil (n_c+1)(1-\alpha) \rceil$, which happens with probability at least $\frac{\lceil (n_c+1)(1-\alpha) \rceil}{n_c+1} \geq 1-\alpha$. Since $1 - \hat{p}(c \mid X_{\mathrm{test}}) = s_{\mathrm{test}}$ by definition of the nonconformity score, the claimed bound follows. (This is the standard split-conformal argument of \citealt{vovk2005algorithmic}, specialized to a single class $c$ -- the ``Mondrian'' category -- following \citealt{vovk2012conditional}; see \citealt{angelopoulos2023conformal} for a modern exposition.)
\end{proof}

\begin{corollary}
\label{cor:conformal-scope}
The exchangeability hypothesis in Theorem~\ref{thm:conformal-coverage} holds automatically when calibration and test points are drawn i.i.d.\ from the \emph{same} distribution. It does \emph{not} automatically hold when calibration is performed on one cohort and coverage is tested on an independently collected cohort under covariate and/or label-prevalence shift -- precisely this paper's TCGA-calibrated, CPTAC-tested setup (Section~\ref{sec:calibration} of the main paper). In that setting Theorem~\ref{thm:conformal-coverage} is not guaranteed to apply: the exchangeability condition it requires is not established between TCGA calibration data and CPTAC test data, so its finite-sample guarantee cannot be invoked here. The paper's own empirical result is consistent with exactly this -- IDC-class empirical coverage reaches $0.894$--$0.947$ for Virchow2's two heads and the ResNet-18 baseline, near the nominal 90\% target, but falls to $0.574$--$0.649$ for both UNI2-h heads (Table~\ref{tab:conformal}), well below it. These differences do not identify the mechanism or degree of any departure from exchangeability. The theorem does not predict which pairs will fail; it only explains why failure under shift is possible at all, consistent with the warning of \cite{ovadia_can_2019} that conformal guarantees calibrated on one distribution can silently fail to transport to another.
\end{corollary}


\begin{table}[ht]
\caption{Brier score (raw, prior-odds, prevalence-aware Platt) and balanced
accuracy (raw vs.\ prior-odds-adjusted threshold) on CPTAC-BRCA,
$n = 106$}
\label{tab:calibration-brier-balacc}
\centering
\small
\begin{tabular}{lcccc}
\toprule
Model & Brier raw & Brier prior-odds & Brier prev.-aware Platt & Bal.\ Acc.\ raw $\to$ prior-odds \\
\midrule
UNI2-h \texttt{attention}       & $0.266$ & $0.076$ & $0.084$ & $0.761 \to 0.765$ \\
UNI2-h \texttt{GAT-MIL}        & $0.323$ & $0.118$ & $0.080$ & $0.750 \to 0.821$ \\
Virchow2 \texttt{attention}     & $0.108$ & $0.053$ & $0.075$ & $0.806 \to 0.781$ \\
Virchow2 \texttt{GAT-MIL}      & $0.102$ & $0.058$ & $0.082$ & $0.816 \to 0.734$ \\
baseline\_cnn \texttt{GAT-SVM} & $0.171$ & $0.076$ & $0.082$ & $0.758 \to 0.609$ \\
\bottomrule
\end{tabular}
\end{table}



\begin{figure}[ht]
  \centering
  \includegraphics[width=\linewidth]{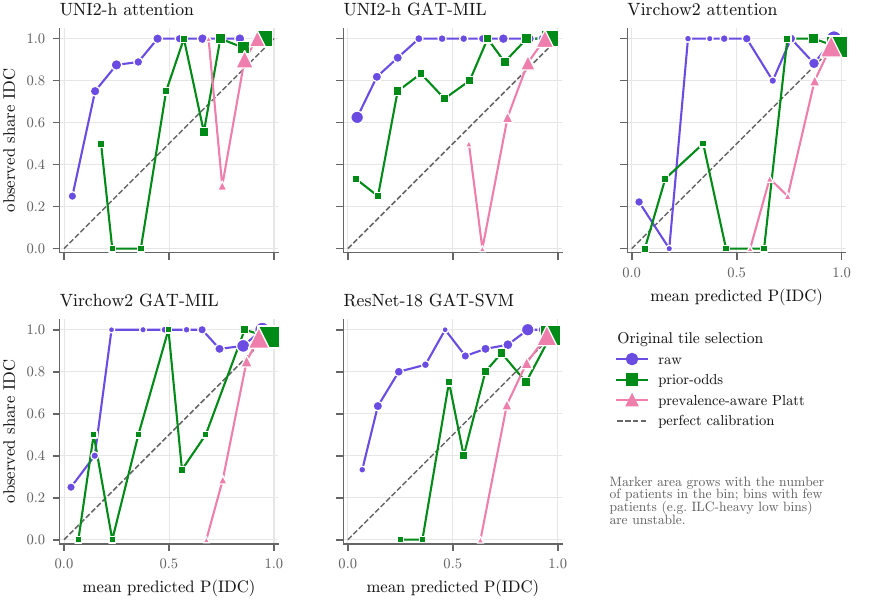}
  \caption{CPTAC reliability diagrams, original tile selection: raw,
  prior-odds, and prevalence-aware Platt probabilities in 10 equal-width bins.
  Marker area grows with the number of patients in the bin; points far from the
  diagonal in sparsely populated low-probability bins rest on very few
  patients.}
  \label{fig:reliability}
\end{figure}

\subsection{Zero-shot external evaluation}
\label{app:zero-shot-ext}
\begin{definition}[Zero-shot external evaluation, as used in this paper]
\label{def:zero-shot-eval}
A backbone-head pair $(\phi, h)$ is evaluated \emph{zero-shot} on an external cohort $\mathcal{D}_{\mathrm{ext}}$ (here, CPTAC-BRCA) if all of the following hold:
\begin{enumerate}
\item Every parameter of $\phi$ (the frozen feature extractor) and $h$ (the classifier head) is fixed before any example from $\mathcal{D}_{\mathrm{ext}}$ is observed, having been trained -- to completion -- only on the development cohort $\mathcal{D}_{\mathrm{dev}}$ (here, TCGA-BRCA).
\item No parameter of $\phi$ or $h$, and no decision threshold applied to $h$'s output, is subsequently updated, fine-tuned, or re-fit using any label, feature statistic, or outcome observed on $\mathcal{D}_{\mathrm{ext}}$.
\item Any model-selection decision made on $\phi$ or $h$ (e.g.\ choosing which of several trained heads to designate as a backbone's primary entry, Section~\ref{sec:cv}) is finalized using only $\mathcal{D}_{\mathrm{dev}}$, strictly before $\mathcal{D}_{\mathrm{ext}}$ is scored.
\item Every example in $D_{\mathrm{ext}}$ receives one final prediction
  under the fixed $(\phi, h)$ configuration. Where several independently
  trained checkpoints of that configuration exist (25 seed/fold
  checkpoints per backbone--head pair in this study), the final
  prediction is formed by a pre-specified aggregation rule (here, an
  unweighted mean) over all checkpoints, without selecting among them
  using $D_{\mathrm{ext}}$.
\end{enumerate}
This is weaker than the zero-shot sense used in some foundation-model literature, where \emph{no task-specific training ever occurs at all} (the model is prompted or queried directly, e.g.\ via a label-free similarity score or a text prompt): $\phi$ and $h$ here \emph{are} trained, just never on $\mathcal{D}_{\mathrm{ext}}$ or its labels. We use ``zero-shot'' throughout for \emph{zero-shot with respect to the external cohort}, consistent with its common usage in external-validation studies of medical imaging models, not zero-shot with respect to training in general.
\end{definition}

\begin{remark}[Two senses of ``zero-shot'' in this paper]
\label{rem:zero-shot-two-senses}
This paper uses ``zero-shot'' in two distinct senses that should not be conflated. The primary sense, formalized in Definition~\ref{def:zero-shot-eval}, describes every backbone-head pair's CPTAC-BRCA evaluation (Section~\ref{sec:cptac-dataset}, Section~\ref{sec:cptac-protocol}'s ``CPTAC inference protocol,'' Figure~\ref{fig:zero-shot}): these heads \emph{are} trained on TCGA-BRCA only. A second, stricter sense applies only to the exploratory LLM baseline (Appendix~\ref{app:start-llm}, ``Exploratory LLM baseline''): there, ``zero-shot'' means the small instruction-tuned LLM (Qwen2.5-0.5B-Instruct) receives no task-specific training whatsoever, in either cohort -- it is prompted directly, at both TCGA-internal and CPTAC evaluation time, with no gradient update ever applied to it. The LLM baseline is therefore zero-shot in \emph{both} senses simultaneously (never trained on the task at all, and in particular never trained on CPTAC), while every other backbone-head pair in this paper is zero-shot only in the first, weaker, external-cohort sense of Definition~\ref{def:zero-shot-eval}.
\end{remark}


\section{Cohort and compute details}
\label{app:cohort}
\label{app:cohort-pre-comp}
\subsection{Cohort, preprocessing, and compute details}
\textbf{TCGA cohort construction.} In terms of data coverage, of the 1{,}098 TCGA-BRCA patients, 778 have a pure-IDC and 201 a pure-ILC \texttt{histological\_type} label (119 other or mixed). Cross-referenced against the manifest, 757 IDC and 191 ILC patients (948 in total) have at least one usable diagnostic slide (DX, primary tumor, not metastatic). From this eligible pool we draw a \textbf{balanced} subsample of 174 ILC and 174 IDC patients ($n=348$). This is an analytical sample for a controlled comparison, not an estimate of natural prevalence. Two natural-prevalence figures are both correct for different denominators and should not be conflated: pure ILC is $201/1{,}098=18.3\%$ of the \emph{full} clinical cohort (including the 119 other or mixed cases we exclude), but $191/948=20.1\%$ of the \emph{slide-eligible pool} we sample from.

To construct the cohort, we sampled up to 174 ILC patients uniformly at random from the eligible ILC pool. Then, for each tissue-source site that contributed an ILC patient, we sampled IDC patients from that \emph{same site} to match the site's ILC count exactly, topping up any remaining shortfall from the pooled leftover IDC patients without further site matching. The objective was to balance classes \emph{within} each contributing site, not only in the pooled 174/174 total. Because the pooled top-up adds IDC patients without site matching, exact within-site balance is not guaranteed: in the final cohort, 12 of the 20 sites are exactly balanced and 8 are not, with the largest imbalance at site AC (26 ILC, 14 IDC) (Appendix~\ref{app:cohort}, Table~\ref{tab:site-counts}). One refinement was applied after the initial construction: 2 ILC patients excluded for missing scanner MPP metadata (not imputed) were replaced by 2 ILC patients from the same eligible pool, keeping the cohort exactly balanced.

The final training set contains 348 patients with 1 DX slide per patient. For the 56 patients with 2 eligible DX slides, we selected the slide with the lexicographically lowest GDC file identifier, a deterministic tie-break with no clinical meaning. The cohort spans 20 tissue-source sites, and \textbf{all 20 sites contain both classes} (verified by assertion before any fold is drawn), which exceeds our originally planned target of at least 2 sites with both classes per fold. Native slide magnification is not uniform. An audit of the full $n=454$
cohort (all 348 TCGA-BRCA and 106 CPTAC-BRCA patients, read from the \texttt{native\_mpp} field already stamped into each patient's saved feature tensor at extraction time) finds native MPP ranging from $0.1644$ to $0.4992\,\mu\text{m/pixel}$ for TCGA-BRCA ($0.2501$ to
$0.4942$ for CPTAC-BRCA), confirming no slide in either cohort exceeds our $0.5\,\mu\text{m/pixel}$ resampling target -- i.e.\ every slide is downsampled, never upsampled, by the common-MPP step in Section~\ref{sec:preprocessing}. (An earlier audit of only the $n=109$ TCGA pilot subset, reported in a previous draft, found 84 of 95 sampled
slides at $40\times$ and 11 at $20\times$, with native MPP ranging from $0.164$ to $0.499$; this full-cohort check supersedes it with consistent, slightly tighter bounds.)

\textbf{CPTAC-external cohort construction.} In terms of coverage, we start from a label set of 134 CPTAC-BRCA patients that we curated
from the GDC clinical morphology and primary diagnosis fields:
``infiltrating duct carcinoma, NOS'' is labeled IDC (98 patients) and
``lobular carcinoma, NOS'' is labeled ILC (12), while 24 patients are excluded (16 with no histology label, 4 with another histology, 3 mixed ductal and lobular, and 1 whose morphology field indicates noninfiltrating disease), leaving 110 labeled patients. Of these, 4 (all labeled IDC: 05BR051, 05BR052, 05BR055, 05BR058) have no slide-microscopy series available in the Imaging Data Commons' CPTAC-BRCA collection and are excluded for lack of a whole-slide image to extract. The final evaluated cohort is 106 patients (94 IDC, 12 ILC).
For the subset of these patients with more than one available slide-microscopy series, we deterministically prefer a series described as ``HE tumor\_tissue'' over a plain ``HE'' series, in the same spirit as TCGA's lexicographic-GDC-identifier tie-break for patients with two eligible DX slides (above).
This 106-patient cohort is the result of our own matching procedure, not the total CPTAC-BRCA population. All 106 patients have usable extracted features (Section~\ref{sec:preprocessing}).

During the initial extraction pass with OpenSlide's DICOM reader, 56 of the 106 patients' slides failed with an \texttt{Unsupported photometric interpretation YBR\_FULL\_422} error on a specific JPEG-2000 transfer syntax (\texttt{1.2.840.10008.1.2.4.91}). OpenSlide (4.0.1) cannot decode this transfer syntax, so we wrote a custom per-frame DICOM reader (\texttt{pydicom} with \texttt{pylibjpeg-openjpeg}) that exposes the same interface to our tiling code. Decoding these slides correctly required one further fix: the files declare a YBR\_FULL\_422 photometric interpretation, but the JPEG-2000 codestream's own internal transform already outputs RGB, and \texttt{pydicom}'s default decoding applies a second, unnecessary YBR-to-RGB conversion on top of it. We confirmed this by comparing decoded output against CPTAC's own pre-rendered reference thumbnails for affected slides, where a white background decoded to $(255, 121, 255)$ instead of near-white, the signature of this double conversion, and we decode with \texttt{raw=True} to skip the redundant conversion. With this reader, all 106 patients' slides were decoded and extracted for all four backbones, with no patient excluded afterwards. Every CPTAC number in this paper is computed on the full $n=106$ set (94 IDC, 12 ILC).

We note a validity caveat on CPTAC-BRCA. With $n_{\mathrm{ILC}}=12$, even a perfect 12/12 detection gives an exact one-sided 95\% Clopper-Pearson lower bound of 0.779 on ILC sensitivity (two-sided interval 0.735--1.0) \citep{clopper1934confidence}. CPTAC can therefore detect a gross failure of external generalization but cannot certify a precise external ILC sensitivity at this count. CPTAC labels, thresholds, and model selection are never used during TCGA development, and CPTAC is evaluated once, zero-shot, on models already locked after TCGA training.

\textbf{Preprocessing} All slides are resampled to a common $0.5\,\mu\text{m/pixel}$ (the finest common target that requires only downsampling across the cohort; see the native-MPP range above) and tiled at $224\times224$ pixels, with tissue detected by Otsu thresholding \citep{otsu1979threshold} on a slide thumbnail (up to 1{,}000 tissue tiles per slide, ranked by tissue fraction when more candidates exist than the cap). TCGA and CPTAC slides go through this identical, format-agnostic pipeline. Frozen tile features are then extracted with four backbones: \textbf{baseline\_cnn}, an ImageNet-pretrained \citep{deng2009imagenet} ResNet-18 \citep{he2016deep} (512-dim, penultimate layer); \textbf{UNI2-h} \citep{chen_towards_2024,noauthor_mahmoodlabuni2-h_nodate} (ViT-H/14 \citep{dosovitskiy2021image}, 1536-dim); \textbf{Phikon-v2} \citep{filiot_phikon-v2_2024} (ViT-L/16, 1024-dim); and \textbf{Virchow2} \citep{zimmermann_virchow2_2024} (ViT-H/14, concatenated class token and mean patch token, 2560-dim). All four backbones see identical tile coordinates per slide, so cross-backbone comparisons are never confounded by different tiling.

\textbf{Provenance} Exact Hugging Face model revisions are pinned and stamped into each extracted feature file (library versions, revision hash, host, timestamp) by our extraction code, and we verified this in place for the CPTAC extraction. For the 348-patient TCGA set, a deployment gap meant this pinning and stamping was not active at extraction time (see Limitations, Section~\ref{sec:limitations}). Phikon-v2's PANCAN-XL pretraining corpus includes 29{,}502 TCGA and 6{,}193 CPTAC WSIs \citep{filiot_phikon-v2_2024,noauthor_owkinphikon-v2_2024}, so we exclude it from the CPTAC external comparison. The same overlap applies to our TCGA development cohort: site-grouped cross-validation keeps sites apart across folds but cannot separate the study cohort from a backbone's pretraining corpus. We therefore report Phikon-v2's internal TCGA results but do not treat them as equivalent to the other backbones' internal results. In both cohorts this is a provenance precaution based on dataset-level overlap; it does not establish that any particular slide or patient in our cohorts was seen during pretraining.

\subsection{Cross-validation and model selection.}
\label{app:protocol}
We use site-grouped 5-fold cross-validation, in which no tissue-source site is split across folds and both classes are present in every fold (both verified by assertion), repeated across 5 seeds. This is in the spirit of the preserved-site validation recommended for TCGA by \citet{howard2021impact}, who assign sites to folds by quadratic programming to balance outcomes. We instead use a greedy bin-packing assignment: sites are sorted by patient count and each whole site goes to the fold with the fewest patients so far. Class balance is not optimized, only checked, so fold class ratios vary (from 40 ILC/30 IDC to 32/38). Each seed shuffles the order of equal-sized sites before sorting, which yields five distinct fold partitions, and also sets the order in which training patients are visited.
Weight initialization is not seeded, so repeated runs of a configuration can differ slightly. 
Each patient's final prediction averages its out-of-fold probability across seeds, and $95$\% confidence intervals come from a patient-level bootstrap with $2,000$ resamples of the saved seed-averaged predictions; they do not include variation from retraining, weight initialization, fold assignment, or head selection \citep{efron1993introduction}.
From each of the 25 seed--fold runs (5 seeds $\times$ 5 folds), we also keep one trained model, or checkpoint, for each backbone--head pair; Section~\ref{sec:cptac-inference} uses these 25 checkpoints to score the external cohort.

\subsection{CPTAC inference protocol Details.}
\label{app:cptac-inf-prot-details}
For the CPTAC zero-shot check (Section~\ref{sec:cptac-results}), we score all 106 CPTAC patients with each of the 25 checkpoints of a backbone--head pair (Section~\ref{sec:cv}). Unlike the TCGA-internal protocol, no CPTAC patient was held out of any training run, so there is no out-of-fold subset, and a patient's final CPTAC prediction is the
unweighted mean of all 25 scores. This is the same averaging rule as the
TCGA-internal protocol, applied to a fixed external population instead of a fold-dependent held-out one -- though the two ensembles differ in size: each TCGA patient's prediction averages 5 out-of-fold scores (one per seed), while each CPTAC patient's prediction averages all 25 (5 seeds x 5 folds), so the two prediction ensembles are not identical in composition, which should be considered when interpreting cross-cohort comparisons. A second difference: for the torch-trained heads, each fold's TCGA out-of-fold predictions come from the final training epoch, whereas the checkpoint we keep, and use to score CPTAC, is the epoch with the highest AUROC on that fold's held-out TCGA patients. CPTAC labels are never used for training, checkpoint selection or prediction, but TCGA and CPTAC predictions therefore come from different epochs of the same runs; for the plain LR and SVM heads the classifier is refit on the same training patients and the two protocols coincide. For the GAT composite heads the scikit-learn classifier is also refit, but on pooled embeddings from the GAT encoder's final epoch for TCGA and its best epoch for CPTAC. For the torch-trained and GAT-composite heads, TCGA and CPTAC predictions therefore come from checkpoints chosen by different rules. The CPTAC results remain an evaluation without any CPTAC-informed model selection, but direct TCGA-versus-CPTAC comparisons for these heads should be read with this difference in mind; we do not quantify its contribution.

\subsection{Per-site cohort composition}
\label{app:site-counts}

Table~\ref{tab:site-counts} gives the full per-site class-count breakdown behind the balance claim in Section~\ref{sec:tcga-dataset} ("all 20 sites containing both classes").

\begin{table}[ht]
\centering
\caption{Final per-site class counts in the 348-patient TCGA-BRCA cohort. Sites are TCGA tissue-source-site codes; $\Delta=$ IDC $-$ ILC.}
\label{tab:site-counts}
\small
\begin{tabular}{lrrrr}
\toprule
Site & ILC & IDC & Total & $\Delta$ \\
\midrule
A2 & 20 & 21 & 41 & +1 \\
AC & 26 & 14 & 40 & -12 \\
AR & 18 & 18 & 36 & 0 \\
E2 & 15 & 15 & 30 & 0 \\
D8 & 11 & 12 & 23 & +1 \\
BH & 10 & 13 & 23 & +3 \\
A8 & 10 & 13 & 23 & +3 \\
A7 & 10 & 11 & 21 & +1 \\
EW & 9 & 11 & 20 & +2 \\
E9 & 10 & 10 & 20 & 0 \\
AO & 6 & 6 & 12 & 0 \\
GM & 6 & 6 & 12 & 0 \\
B6 & 6 & 6 & 12 & 0 \\
OL & 5 & 5 & 10 & 0 \\
LL & 5 & 5 & 10 & 0 \\
C8 & 3 & 4 & 7 & +1 \\
AQ & 1 & 1 & 2 & 0 \\
LD & 1 & 1 & 2 & 0 \\
S3 & 1 & 1 & 2 & 0 \\
WT & 1 & 1 & 2 & 0 \\
\midrule
Total & 174 & 174 & 348 & 0 \\
\bottomrule
\end{tabular}
\end{table}
\FloatBarrier

\subsection{Code and data availability}
\label{app:code}

All code (extraction, training, evaluation, ablations, this paper's \LaTeX{} source) is released at \url{https://github.com/labayifa/pathology-ilc-idc-class-separation}. Trained checkpoints ($\sim$2,050 files, $\sim$8.7GB) are hosted in a private Hugging Face dataset repository, available on request.
Raw per-tile feature tensors derived from UNI2-h, Phikon-v2, and Virchow2 are \emph{not} redistributed: all three are released under non-commercial, no-redistribution terms (e.g.\ CC-BY-NC-ND), and a tile-level feature tensor is a close-to-reversible derivative of its source foundation model's weights, not merely of the (already-restricted) source whole-slide image. TCGA-BRCA and CPTAC-BRCA slide images themselves are available from GDC and IDC respectively under their own data use agreements, which we do not redistribute. Site-level cohort assignments, fold definitions, and all result CSVs (no slide-derived pixel data) are included in the code repository.

\subsection{Compute and resources}
\label{app:compute}

All GPU work (feature extraction, head training, zero-shot CPTAC evaluation) ran on a single AWS \texttt{g5.2xlarge} instance: 1$\times$ NVIDIA A10G (23{,}028MiB), 8 vCPUs, 30GB RAM, 290GB disk, NVIDIA driver 595.112.07. Local development, the initial BACH smoke test, and exploratory work used an Apple M1 Pro (MPS backend). Tile-level throughput varied by extraction path: $\sim$27 tiles/s for CUDA-batched foundation-model forward passes on the A10G against already-decoded tiles; $\sim$5.6--6.6 tiles/s for the same forward pass locally on MPS; and, for the CPTAC cohort's DICOM-encoded slides specifically (Section~\ref{sec:cptac-dataset}), throughput was typically decode-bound rather than model-bound, ranging from $\sim$1.8 to $\sim$16 tiles/s per patient depending on how much of each 1{,}000-tile budget required a fresh JPEG~2000 frame decode versus hitting the frame cache. Classifier-head training itself is cheap at this scale (frozen tile features, small heads, $\leq$50 epochs) and was not separately profiled; it is dominated in wall-clock terms by feature extraction, which is the only stage we tracked precisely enough to report here. We did not track cumulative GPU-hours across the full study and do not report a single total; the components above are what we can state with confidence.


\subsection{SGD-failure and ensembling: an n=109 pilot, not re-verified at n=348}
\label{sec:extra-experiments-sgd-failure}
\label{app:extra-experiments-sgd-failure}
The main paper's Methods section (``Ablation grids (robustness checks, not model selection)'') mentions that a third ablation grid -- dropout $\times$ epochs $\times$ optimizer $\times$ scheduler, 144 runs -- ``produced the SGD-failure and ensembling observations in an earlier $n=109$ pilot of this same protocol'' but was not re-run at the paper's full $n=348$ scale, and that this choice is reported explicitly rather than silently carried forward as if re-verified. This note details exactly what those two observations are, computed directly from the pilot's raw per-config results (Table~\ref{tab:dropout-grid-summary}, Table~\ref{tab:dropout-grid-full}).

\textbf{The SGD failure is backbone-and-head-specific, not a general SGD problem.} Averaged over all 18 dropout/epoch/scheduler combinations in each cell, \texttt{baseline\_cnn}+\texttt{mlp} trained with SGD collapses to a mean AUROC of $0.477$ (range $0.430$--$0.573$, i.e.\ at or below chance for every one of its 18 configurations) against $0.747$ for the identical head and backbone trained with Adam -- a near-total failure, not an occasional bad run. Critically, this does \emph{not} generalize to ``SGD is broken'': \texttt{baseline\_cnn}+\texttt{mil} under SGD is essentially unaffected (mean $0.716$, if anything slightly \emph{above} its own Adam counterpart's $0.688$), and \texttt{uni2h}+\texttt{mlp} under SGD degrades only mildly ($0.869$ vs.\ $0.892$ for Adam). The failure is specific to the (\texttt{baseline\_cnn}, \texttt{mlp}, SGD) combination in this pilot, consistent with an optimization pathology particular to that one architecture-optimizer pairing (e.g.\ a learning-rate/architecture mismatch) rather than a property of SGD as an optimizer in general.

\textbf{Ensembling did not beat the best single configuration at this scale.} Two mean-probability ensembles of saved per-patient predictions (Table~\ref{tab:ensembling-results}) reach AUROC $0.909$ and $0.900$ -- both below the grid's own best single configuration ($0.920$, \texttt{uni2h\_mil}, Adam). This is a negative result at $n=109$: combining a small number of already-correlated UNI2-h-backbone heads did not add value over the single best-performing one. We report it as observed, not as evidence that ensembling cannot help in general -- only two small ensembles were tried, both built from the same backbone's heads, so this does not rule out gains from ensembling across backbones or from a larger, more diverse ensemble.

\textbf{Scope and caveats.} Both observations come from the $n=109$ pilot cohort (an earlier, smaller cohort than the paper's primary $n=348$ balanced sample) and from single runs per configuration, not repeated across seeds or folds like the primary architecture sweep (Section~\ref{sec:cv} of the main paper) -- so, unlike the primary sweep's results, these numbers carry no multi-seed variance estimate and should be read as a pilot-scale diagnostic, not a confirmed effect at the paper's main scale. We deprioritized re-running this grid at $n=348$ in favor of completing the four-backbone architecture sweep and the CPTAC external evaluation before the submission deadline (the same trade-off the main paper's Limitations section already states); these pilot numbers are reported here for completeness and transparency, not as claims carried into the main paper's results.

\section{Supplementary Experiments}
\label{app:supplement}

\subsection{The CPTAC-BRCA decoding fix: what failed and why}
\label{app:cptac-decoding}
\textbf{The initial decoder.}
By default, we read all slides with OpenSlide (4.0.1), the standard whole-slide-image library. The two cohorts use different formats: \texttt{.svs} files for TCGA-BRCA, and DICOM Slide Microscopy (SM) objects from the NCI Imaging Data Commons for CPTAC-BRCA. OpenSlide reads both formats in general, but it failed on 56 of the 106 selected CPTAC-BRCA slides, raising an ``Unsupported photometric interpretation YBR\_FULL\_422'' error. These files combine the JPEG 2000 transfer syntax (\texttt{1.2.840.10008.1.2.4.91}) with that photometric interpretation, a combination OpenSlide's DICOM reader does not support. We therefore wrote a separate reader (\texttt{code/dicom\_tiled\_slide.py}) that is used whenever OpenSlide fails, invoked by a dispatch function (\texttt{open\_slide\_any()}) that tries OpenSlide first and falls back to our reader. It decodes individual \texttt{TILED\_FULL} frames lazily via
\texttt{pydicom.pixels.pixel\_array(..., decoding\_plugin="pylibjpeg")}, so a tile read only decodes the handful of frames it overlaps, not the whole multi-gigabyte slide, and exposes an OpenSlide-compatible interface (\texttt{read\_region}/\texttt{get\_thumbnail}/\texttt{properties}), so the rest of the pipeline (\texttt{tile\_and\_extract.py}, \texttt{extract\_additional\_models.py}) changes in only one place.

Our first version of the reader used \texttt{pydicom}'s default decoding path (\texttt{raw=False}). Its output looked numerically plausible (correct shape, values in 0--255, a reasonable mean), but on these files the JPEG 2000 decoder already returns RGB, and the default path applied a second YBR-to-RGB conversion on top. As a result, a white background was decoded as $(255,121,255)$ instead of near-white, which is what the YCbCr-to-RGB formula produces when applied to input that is already RGB. The rendered patient's full thumbnail compared to CPTAC's own pre-rendered reference thumbnail for the same patient showed a near-uniform magenta wash reading as $\sim$3.6\% tissue, against dense, correctly H\&E-colored tissue in the reference. Setting \texttt{raw=True} skips this conversion and fixed the colors.

\begin{figure}[ht]
\centering
\includegraphics[width=0.6\textwidth]{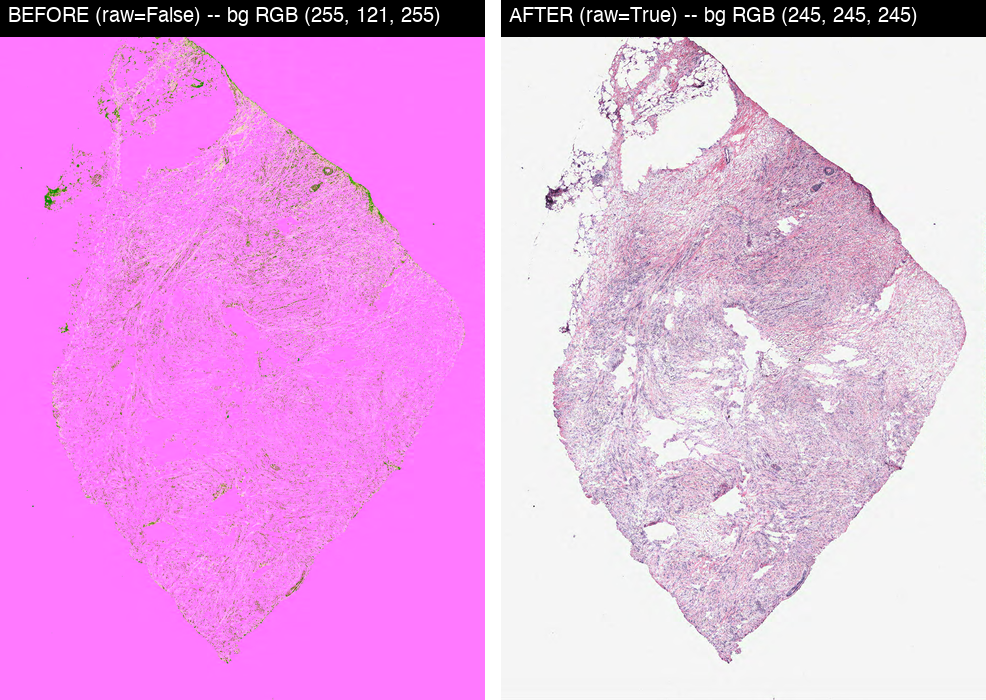}
\caption{CPTAC-BRCA patient 05BR031, same slide decoded two ways.
\textbf{Left}: pydicom's default path (\texttt{raw=False}), which applies
a second, unneeded YBR-to-RGB conversion on top of the JPEG~2000
decoder's already-RGB output, producing a uniform magenta wash
(background median RGB $(255,121,255)$). \textbf{Right}: the fix
(\texttt{raw=True}), which skips the redundant conversion and recovers
correct H\&E coloring (background median RGB $(245,245,245)$), matching
CPTAC's own reference rendering of this slide.}
\label{fig:decoding-fix-comparison}
\end{figure}


\textbf{Current state.} All 106 matched CPTAC-BRCA slides are now decoded successfully and checked against CPTAC's reference thumbnails, and features were extracted from them for all four backbones (ResNet-18, UNI2-h, Phikon-v2, Virchow2); the 24 patients extracted before the fix were re-extracted and re-checked. The main-text results use this OpenSlide-first dispatch (OpenSlide for 50 slides, our reader for the 56 JPEG 2000 slides). The released code and the diversity-aware re-extraction of Appendix~\ref{app:tile-selection} instead route every DICOM slide through our reader, so for those 50 slides the \ref{app:tile-selection} comparison also changes the decoder.

\textbf{Reader-stratified results.} The reader split follows the
transfer syntax and is confounded with class (OpenSlide: 41 IDC / 9 ILC; our reader: 53 IDC / 3 ILC), so subset AUROC is not interpretable for our reader's subset and we compare IDC patients only. Within IDC, slides decoded by our reader receive a higher mean P(IDC) than OpenSlide slides for all five pipelines (e.g.\ UNI2-h GAT-MIL 0.533 vs.\ 0.428), and UNI2-h's IDC conformal coverage is lower on OpenSlide slides (0.463--0.585) than on slides decoded by our reader (0.660--0.698). UNI2-h's coverage shortfall is therefore not driven by our reader. Because reader coincides with transfer syntax, and possibly acquisition batch, these subsets cannot separate decoder effects from acquisition effects.
\label{app:class-head}

A separate, earlier-pipeline question is which tiles are selected per slide in the first place; Appendix~\ref{app:tile-selection} reports a diversity-aware alternative to the current tissue-fraction ranking, now validated end to end against this paper's own discrimination, calibration, and conformal-coverage results.

%


\subsection{Diversity-aware tile selection: a completed sensitivity analysis}
\label{app:tile-selection}

\begin{figure}[ht]
  \centering
  \includegraphics[width=\linewidth]{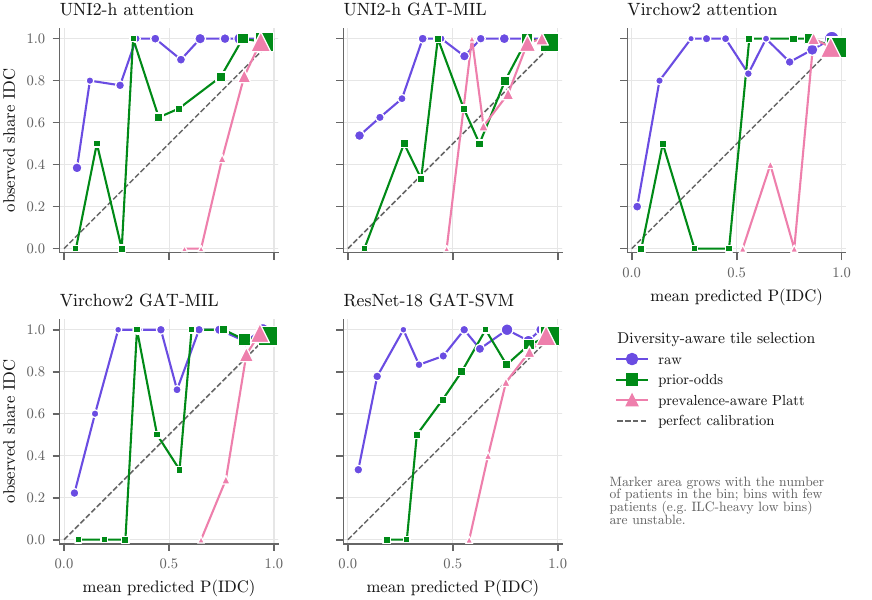}
  \caption{Reliability diagrams under diversity-aware tile selection, same
  layout as Figure~\ref{fig:reliability}.}
  \label{fig:reliability-diversity}
\end{figure}

Section~\ref{sec:preprocessing} keeps, per slide, the 1{,}000 candidates
with the highest Otsu-based tissue fraction. Inspired by
\citet{astruc2026lessismore}'s tile-selection method for curating
Earth-observation pretraining archives -- which selects data diverse both
locally (favoring spatially rich regions over near-uniform ones) and
globally (avoiding redundant, near-duplicate observations), using only a
frozen encoder's own embeddings -- we prototyped an analogous criterion: greedy farthest-point (coreset) selection in frozen UNI2-h embedding space, seeded by the single highest-tissue-fraction tile so it still respects the existing quality signal. Because the selection coordinates come from UNI2-h's own embedding space and are then reused unchanged for every backbone, this is a UNI2-h-embedding-guided sensitivity analysis, not a demonstration that the same selection criterion is optimal, or even applicable, in another backbone's representation space. We use it in two configurations. The embedding-space comparison below (Table~\ref{tab:tile-selection-real}) selects $200$ tiles from each slide's existing $1,000$ tissue-fraction-selected tiles. The end-to-end re-evaluation (Tables~\ref{tab:tier2-cptac}--\ref{tab:tier2-coverage}, Figures~\ref{fig:reliability-diversity}) instead keeps 1,000 tiles, matching the original pipeline's tile budget, chosen from a larger pool of the 3,000 highest-tissue-fraction candidates. Both pools are still ranked by tissue fraction rather than drawn from a fresh scan of the whole slide, so on saturated slides even the larger pool remains a scan-order band and cannot recover regions outside it.

\begin{table}[ht]
\caption{Diversity-selected vs.\ tissue-fraction-selected 200-tile subsets
of each slide's existing 1{,}000 extracted UNI2-h tiles (cosine metric).
Lower \texttt{coverage\_radius\_max} means better worst-case coverage;
higher mean pairwise distance means the selected set is more internally
spread out. Overlap is tiles common to both selections, out of 200.}
\label{tab:tile-selection-real}
\centering
\footnotesize
\begin{tabular}{@{}p{0.18\textwidth}ccc@{}}
\toprule
Patient (class, site) & Mean pairwise dist.\ (naive $\to$ diverse) & \texttt{coverage\_radius\_max} (naive $\to$ diverse) & Overlap \\
\midrule
TCGA-A2-A04P (IDC, A2) & $0.987 \to 1.033$ & $1.363 \to 0.718$ & $30/200$ \\
TCGA-A2-A04R (IDC, A2) & $0.942 \to 1.083$ & $1.081 \to 0.814$ & $22/200$ \\
TCGA-A2-A0CK (ILC, A2) & $1.080 \to 1.129$ & $1.200 \to 0.802$ & $43/200$ \\
\bottomrule
\end{tabular}
\end{table}
This spatial-narrowness pattern generalizes: repeating the identical comparison ($K=200$, UNI2-h embeddings, cosine metric) across all 454 patients in both cohorts, rather than just these 3, diversity selection improves embedding-space coverage (lower \texttt{coverage\_radius\_max}) in $452/454$ patients ($99.6\%$) and improves spread (higher mean pairwise distance) in $444/454$ ($97.8\%$), with a $\sim$31\% average reduction in coverage radius ($31.8\%$ for ILC patients, $30.6\%$ for IDC -- no class-specific effect). The improvement holds both for fully tissue-fraction-saturated slides ($100\%$ / $98.7\%$ of patients improved on the two metrics) and for non-saturated slides ($97.4\%$ / $93.4\%$), so it is not purely an artifact of saturation forcing a tie-break: tissue fraction is a weak diversity signal even when it is not fully tied. The two methods select substantially different tiles throughout (mean overlap $19.6\%$ of the 200 selected tiles).

\textbf{The one finding worth keeping regardless of whether this method is
ever adopted:} tissue-fraction saturation (every one of the 1,000 extracted tiles at tissue fraction $1.000$) occurs in $83.3\%$ of the full $n=454$ cohort ($91.1\%$ of 348 TCGA-BRCA patients, $57.5\%$ of 106 CPTAC-BRCA patients), audited directly from the \texttt{tissue\_fraction} tensor already saved in every patient's extracted feature file -- no slide re-access was needed for this check. The scan-order fallback this implies is independently confirmed, not just inferred: of the 378 saturated slides, every one (100\%) has its kept tiles stored in exact row-major (scan) order, matching the order in which \texttt{tile\_grid\_for\_slide()} generates candidates before the stable sort; under full ties, that sort cannot change their order.

Among the 76 non-saturated slides, none are in this order. The ``narrow, contiguous region'' description also holds quantitatively: saturated slides' kept tiles span a median ratio of $0.30$ distinct row positions to distinct column positions (mean $0.37$), against a median of $1.03$ (mean $1.14$) for non-saturated slides, which sample
proportionally in both dimensions -- saturated slides are systematically compressed into roughly a third as many rows as columns, consistent with a truncated band near the top of each slide. Within TCGA, saturation affects ILC and IDC patients almost identically ($91.4\%$ vs.\ $90.8\%$), so this is not a failure mode specific to ILC's diffuse growth pattern.

A natural next question is whether this selection difference changes any downstream result. We answered it directly: all 454 patients (348 TCGA-BRCA + 106 CPTAC-BRCA) were re-tiled with the end-to-end configuration above (1,000 tiles from a 3,000-candidate pool; 439/454 patients reach the full 1,000, the rest have fewer tissue tiles), features were re-extracted for all four backbones at the same diversity-selected coordinates per slide, and all 44 architecture-sweep configurations were re-evaluated under the diversity-aware tile-selection pipeline, with the trainable classifier configurations retrained from scratch under the same site-grouped 5-fold x 5-seed protocol as Section~\ref{sec:cv}. Discrimination is essentially unaffected: all five CPTAC zero-shot backbone-head pairs move by at most 0.016 AUROC
(Table~\ref{tab:tier2-cptac}); we do not have a dedicated repeated-run estimate for this experiment, so we do not characterize this move as within or outside any particular noise floor. Raw calibration, however, diverges by backbone in opposite directions -- Brier improves for both UNI2-h heads but worsens for both Virchow2 heads (Table~\ref{tab:tier2-cptac}) -- and conformal coverage is not a stable property of a backbone across tile-selection pipelines: Virchow2 \texttt{attention}'s CPTAC IDC coverage, which holds the 90\% target under the original protocol (Table~\ref{tab:conformal}), fails it under diversity-selected tiles (Table~\ref{tab:tier2-coverage}), the same failure mode Section~\ref{sec:discussion}'s Discussion also notes can arise for either backbone depending on tile selection. This sharpens, rather than weakens, this paper's central claim: reliability under shift tracks the specific backbone$\times$head$\times$tile-selection pipeline, not the backbone alone. Because this re-extraction also switched the 50 OpenSlide-decoded CPTAC slides to our reader (Appendix~\ref{app:cptac-decoding}), we split the changes by original reader. Virchow2 attention's IDC coverage falls in both subsets (0.854 to 0.585 on the OpenSlide slides; 0.925 to 0.774 on slides already decoded by our reader, whose decoder did not change), so its coverage loss is not a decoder artefact. UNI2-h's Brier improvement, by contrast, is concentrated in the OpenSlide subset (0.262 to 0.176 for attention, 0.344 to 0.160 for GAT-MIL, versus 0.269 to 0.243 and 0.304 to 0.277 on the other slides), where reader and tile selection changed together, so it cannot be attributed to tile selection alone.

\begin{table}[htbp]
\floatconts
  {tab:tier2-cptac}%
  {\caption{CPTAC zero-shot evaluation under diversity-aware tile selection vs.\ the
  original tissue-fraction selection (Section~\ref{sec:preprocessing}). The ``orig'' column is a separately regenerated run of the same tissue-fraction pipeline reported in Table~\ref{tab:discrimination}, under the same checkpoint-ensembling procedure; it differs from Table~\ref{tab:discrimination} by at most 0.002
AUROC. AUROC moves by at most 0.016 and balanced accuracy by at most $0.092$
(Virchow2 GAT-MIL); raw Brier diverges by backbone -- improving for UNI2-h,
worsening for Virchow2 -- by larger margins still. We do not have a
dedicated repeated-run estimate for this experiment, so we do not
characterize any of these moves as within or outside a particular noise
floor, or attribute them to a specific cause.
  }}%
  {\footnotesize
  \begin{tabular}{lccc}
  \bfseries Backbone / head & \bfseries AUROC (orig $\to$ T2) & \bfseries Brier raw (orig $\to$ T2) & \bfseries Bal.\ acc.\ raw (orig $\to$ T2)\\
  UNI2-h \texttt{attention} & 0.924 $\to$ 0.931 & 0.266 $\to$ \textbf{0.211} & 0.761 $\to$ 0.787\\
  UNI2-h \texttt{GAT-MIL}   & 0.914 $\to$ 0.898 & 0.323 $\to$ \textbf{0.222} & 0.750 $\to$ 0.788\\
  Virchow2 \texttt{attention} & 0.893 $\to$ 0.900 & 0.108 $\to$ \textbf{0.145} & 0.806 $\to$ 0.751\\
  Virchow2 \texttt{GAT-MIL}   & 0.881 $\to$ 0.886 & 0.102 $\to$ \textbf{0.166} & 0.816 $\to$ 0.724\\
  ResNet-18 \texttt{GAT-SVM}  & 0.867 $\to$ 0.863 & 0.171 $\to$ 0.187 & 0.758 $\to$ 0.782
  \end{tabular}}
\end{table}

\begin{table}[htbp]
\floatconts
  {tab:tier2-coverage}%
  {\caption{Empirical class-conditional conformal coverage on CPTAC at $\alpha=0.10$
  (nominal 90\% per class), original tissue-fraction tile selection vs.\ an
  independently re-extracted, diversity-aware tile-selection pipeline. Exact Clopper--Pearson 95\% CIs for IDC (n = 94) are shown only for Virchow2 attention, the one row discussed in text; other rows report point estimates only. Virchow2 attention's IDC coverage, which holds the
target under the original pipeline, fails it under diversity tiles,
showing the same failure mode is not unique to UNI2-h. ResNet-18/GAT-SVM's IDC coverage is identical to 5 significant figures under both pipelines, included for contrast. Virchow2 attention's mean set size below one under diversity tiles reflects 7 of 106 patients (6.6\%) receiving an empty prediction set and none a two-class set; no other row, under either pipeline, has an empty set.}}%
  {\footnotesize
  \begin{tabular}{lccc}
  \bfseries Backbone / head & \bfseries ILC cov.\ (orig $\to$ T2) & \bfseries IDC cov.\ (orig $\to$ T2) & \bfseries  Set size (orig $\to$ T2)\\
  UNI2-h \texttt{attention} & 1.000 $\to$ 1.000 & 0.649 $\to$ 0.660 & 1.42 $\to$ 1.12\\
  UNI2-h \texttt{GAT-MIL}   & 1.000 $\to$ 1.000 & 0.574 $\to$ 0.649 & 1.11 $\to$ 1.23\\
  Virchow2 \texttt{attention} & 0.833 $\to$ 0.750 & \textbf{0.894 [0.813, 0.948] $\to$ 0.691 [0.588, 0.783]} & 1.19 $\to$ 0.93\\
  Virchow2 \texttt{GAT-MIL}   & 0.750 $\to$ 0.750 & 0.947 $\to$ 0.915 & 1.23 $\to$ 1.09\\
  ResNet-18 \texttt{GAT-SVM}  & 1.000 $\to$ 1.000 & 0.947 $\to$ 0.947 & 1.77 $\to$ 1.75
  \end{tabular}}
\end{table}

\end{document}